\documentclass[lettersize,journal]{IEEEtran}
\usepackage[T1,OT1]{fontenc}
\usepackage{amsmath,amsfonts,amssymb}
\usepackage{algorithmic}
\usepackage{algorithm}
\usepackage{array}
\usepackage{tabularx}
\usepackage[caption=false,font=normalsize,labelfont=sf,textfont=sf]{subfig}
\usepackage{textcomp}
\usepackage{stfloats}
\usepackage{placeins}
\usepackage{url}
\usepackage{hyperref}
\usepackage{verbatim}
\usepackage{graphicx}
\usepackage{cite}
\usepackage{booktabs}
\usepackage{bm}
\usepackage{booktabs}
\usepackage{multirow}
\usepackage{colortbl}
\usepackage{xcolor}
\usepackage{tikz}

\usetikzlibrary{shapes.geometric, arrows.meta, positioning, calc, backgrounds, fit, chains}

\begin{document}

\title{Semantically-guided Dynamic Metric Learning for Zero-Shot Urban Traffic State Inference: Leveraging LLM-Augmented Knowledge Graphs}

\author{Guilong~Li, 
        Qionghua~Liao,  
        Junlin~He,
        Hanyu~Sun,
        Zihan~Wan,
        and~Wei~Ma*,~\IEEEmembership{Member,~IEEE}

\thanks{Guilong Li, Qionghua Liao, Junlin He, Hanyu Sun, Zihan Wan, and Wei Ma are with the Department of Civil and Environmental Engineering, The Hong Kong Polytechnic University, Hung Hom, Kowloon, Hong Kong, China (e-mail: guilong97.li@connect.polyu.hk; qionghua.liao@connect.polyu.hk; junlinspeed.he@connect.polyu.hk; hanyu-alex.sun@connect.polyu.hk; 22062327r@connect.polyu.hk).}

\thanks{Corresponding author: Wei Ma (e-mail: wei.w.ma@polyu.edu.hk).}
}

\markboth{IEEE Transactions on Intelligent Transportation Systems}%
{Li \MakeLowercase{\textit{et al.}}: Semantically-guided Dynamic Metric Learning}

\maketitle

\begin{abstract}
    Comprehensive traffic state awareness is essential for modern transportation management, yet full sensor coverage across urban transportation systems remains impractical due to cost constraints. To bridge this gap, this study targets zero-shot urban traffic state inference for unseen nodes lacking detector deployment by proposing a Semantically-guided Dynamic Metric Learning (SDML) framework. Unlike existing methods tied to spatial proximity, SDML constructs a Large Language Model (LLM)-augmented Knowledge Graph (KG) to model traffic nodes as semantic entities within the heterogeneous contexts shaping urban traffic dynamics. It synergizes structured KG representation with the powerful semantic reasoning of LLMs, yielding semantic embeddings as node priors through KG embedding techniques. Building upon these priors, SDML develops a dynamic metric learning model that characterizes traffic state similarities between nodes within a latent metric space. To capture time-varying traffic state correlations among nodes, this model extends conventional metric learning by conditioning learned metrics on temporal contexts, enabling dynamic similarity quantification. The similarity-based formulation inherits the strong generalization capability of metric learning, while achieving remarkable superiority in computational complexity, inference efficiency and model interpretability. Validation on real-world traffic flow and parking datasets demonstrates that SDML outperforms state-of-the-art baselines, including LLM-based approaches. Furthermore, its lightweight design enables millisecond-level inference at low computational cost, especially compared with methods that require LLMs at inference time.

    \end{abstract}

\begin{IEEEkeywords}
Urban Traffic State, Zero-Shot Inference, Metric Learning, Knowledge Graph, Large Language Model.
\end{IEEEkeywords}

\section{Introduction}

Nowadays, intelligent transportation systems (ITS) pose a high demand for comprehensive, network-wide traffic state awareness for advanced traffic management and planning \cite{Xu2023AGNP,Liu2024Network-wide}. However, urban sensing networks are typically sparse in practice, as full-coverage sensor deployment incurs prohibitive deployment and maintenance costs \cite{Nie2022Correlating}. Consequently, zero-shot traffic state inference for unseen nodes without detector coverage has emerged as a critical and urgent task.

The core challenge of zero-shot inference lies in the complete absence of historical observations at target nodes. This leaves inference largely dependent on observations from seen nodes (precluding direct use of temporal models requiring target histories), making the characterization of relationships between seen and unseen nodes (e.g., neighbor identification) central to the task. Rooted in zero-shot learning theory \cite{Wang2019A}, this task essentially demands an effective prior for bridging unseen and seen nodes. As a representative line of work targeting the zero-shot setting, graph-based spatiotemporal kriging typically represents the network as a set of homogeneous spatial nodes or locations and relies on a spatial proximity-based prior, encoded in a predefined adjacency matrix, to bridge seen and unseen nodes \cite{wu2021inductive,zhou2025mogernn,zheng2023increase}. Incorporating graph neural networks (GNNs) for message aggregation, these methods have demonstrated effectiveness in highway scenarios, particularly for traffic speed estimation \cite{wu2021inductive,zhou2025mogernn}.

\begin{figure}[ht]
    \centering
    \subfloat[]{%
        \includegraphics[width=0.45\linewidth]{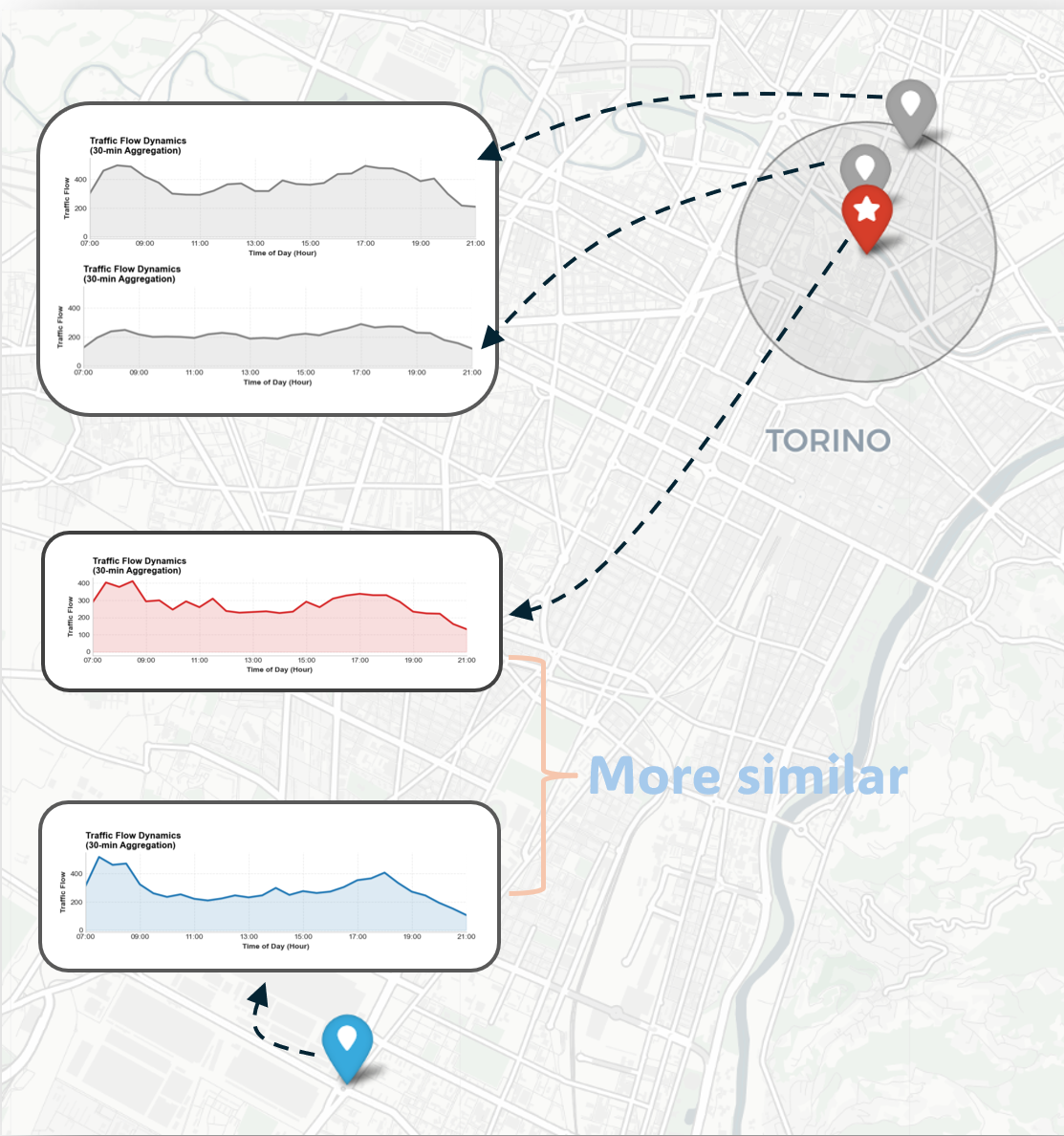}
        \label{fig:intro1}
    }
    \hspace{0.01\linewidth}
    \subfloat[]{%
        \includegraphics[width=0.45\linewidth]{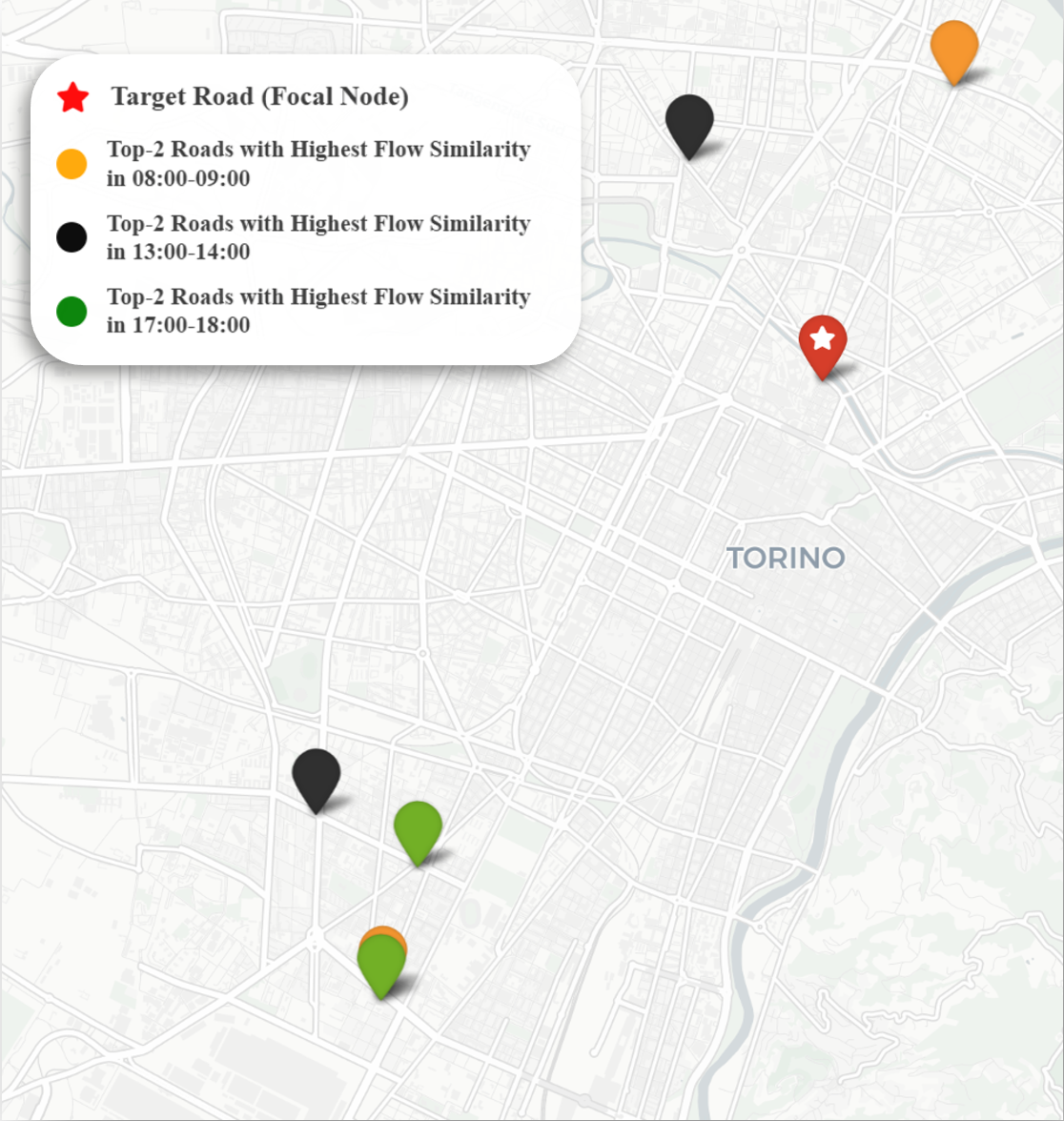}
        \label{fig:intro2}
    }
    \caption{Empirical observations of urban traffic patterns in Torino. (a) Mismatch between spatial proximity and traffic state similarity. (b) Time-varying traffic state neighbors.}
    \label{fig:intro-illustration}
\end{figure}

In urban scenarios, however, traffic states are shaped by the intrinsic attributes of nodes and their interactions with the surrounding heterogeneous urban environment, rather than being dominated by pure spatial proximity \cite{zhang2024context} (see Fig.~\ref{fig:intro-illustration}(a)). Moreover, traffic-state relationships among nodes often vary over time (see Fig.~\ref{fig:intro-illustration}(b)), making fixed, predefined spatial proximity insufficient to capture these dynamic relationships. Consequently, these methods face substantial challenges in urban traffic-state inference.

Recently, LLMs have increasingly been adopted as base models for traffic-state inference, particularly time-series forecasting \cite{Liu2025ST-LLM:,Guo2024Towards}. Nevertheless, their computational and operational costs, together with limitations in inference efficiency, constrain practical deployment. Moreover, their black-box nature, unclear knowledge boundaries, and hallucination risks pose challenges to reliable ITS applications.

To address these challenges, this study proposes a Semantically-guided Dynamic Metric Learning (SDML) framework for zero-shot urban traffic state inference. Different from spatial proximity-based paradigms, SDML conceptualizes traffic nodes as semantic entities via an LLM-augmented knowledge graph (KG). It first constructs a factual KG from objective information, such as intrinsic node attributes, and then uses LLMs to extend this factual backbone through controlled semantic inference. KG embedding subsequently yields semantic representations of traffic nodes, serving as semantic priors that capture functional and contextual relationships among nodes beyond geographic proximity. Furthermore, compared with representations obtained directly from LLMs\cite{he2025geolocation,nie2025joint}, this approach provides explicit, verifiable knowledge boundaries and facilitates task alignment.

Building on these semantic representations, the proposed dynamic metric learning model establishes their alignment with traffic-state similarity within a learned metric space. Given that traffic-state neighbors often vary over time (see Fig.~\ref{fig:intro-illustration}(b)), we make this alignment time-dependent by integrating temporal context with semantic representations. Thus, the model formulates inference mainly as dynamic neighbor discovery, with the retrieved seen neighbors providing current observations as references for any given unseen node. This formulation supports a lightweight architecture, while the retrieved neighbors and their aggregation weights provide a traceable basis for interpreting each estimate.

The proposed SDML framework is validated on two real-world urban traffic datasets covering traffic flow and parking vacancy. Extensive experiments on both scenarios demonstrate that the SDML framework achieves superior performance over baseline methods, including LLM-based methods. Furthermore, controlled comparisons and ablation studies demonstrate the benefits of both the LLM-augmented KG representations and the dynamic metric learning architecture. The computational efficiency evaluation further demonstrates that SDML maintains low inference latency even in large-scale settings (involving thousands of nodes). The code and supporting resources are publicly available.\footnote{\url{https://github.com/liguilong3/SDML-Traffic}}

The remainder of this paper is organized as follows. Section~\ref{sec:related_work} reviews the related work. Section~\ref{sec:methodology} elaborates on the proposed SDML framework in detail. Section~\ref{sec:experiments} presents the experimental settings and comprehensive results. Finally, Section~\ref{sec:conclusion} concludes the findings of this paper.

\section{Related Work}
\label{sec:related_work}

\subsection{Traffic State Inference}

With limited sensor observations, traffic state inference primarily concerns the estimation of unobserved traffic states. Traffic data imputation has long been an active research area addressing this task, with methods that exploit temporal patterns and inter-node dependencies to reconstruct missing values in incomplete observations. As a representative approach, tensor-based methods address this problem by organizing traffic-state data for all nodes into a spatiotemporal tensor and inferring its latent structure from observed entries \cite{chen2018spatial,chen2019bayesian,9548664}. Another research line employs graph-based spatiotemporal imputation methods to learn temporal patterns and inter-node dependencies through graph-based information aggregation \cite{cini2022filling,liu2023pristi}. Recent extensions introduce consistency-based generation, dynamic graph construction, and physical constraints \cite{solis2025costi,ijcai2025p382,xue2024network}. However, conventional applications of these methods focus on recovering incomplete sensor records and typically use at least partial historical observations of target nodes for model construction (e.g., learning node-specific temporal patterns and inter-node relationships). Such reliance limits their direct applicability to nodes without sensor deployment, whose observations are completely unavailable, motivating zero-shot traffic state inference.

\subsection{Zero-Shot Traffic State Inference}

Zero-shot traffic state inference focuses on nodes characterized by a complete absence of traffic-state observations, corresponding to locations without detector coverage in the real world. Following the zero-shot learning paradigm \cite{Wang2019A,fdez2022target}, this task uses strictly disjoint training and test node sets, requiring a model to learn from observations of seen nodes and generalize to unseen nodes.

Since the training and test categories (e.g., seen and unseen nodes in this study) are strictly disjoint, zero-shot inference universally relies on a predefined prior to serve as the bridge for knowledge transfer from the seen to the unseen domains \cite{Wang2019A,wang2019survey}. Currently, predefined priors for traffic state inference are typically classified into two categories. The first category is represented by a line of work that frames the task as spatiotemporal kriging and uses spatial proximity within the traffic network as a prior to characterize correlations between nodes \cite{wu2021inductive}. Under this prior, the task can be fundamentally viewed as a spatial interpolation problem. The second category leverages the inherent reasoning capabilities and extensive world knowledge of LLMs to achieve zero-shot generalization, thereby implicitly exploiting LLM-derived semantic prior.

The methods with spatial priors (represented here by work on spatiotemporal kriging) originate from classical geostatistics, with Ordinary Kriging (OKriging) serving as a representative approach \cite{cressie1988spatial}. However, these methods only quantify geographic proximity while overlooking the topological structure of traffic networks, thus showing limited adaptability to traffic scenarios. To address this limitation, researchers have introduced graph neural networks (GNNs) to characterize structural spatial correlations, giving rise to a series of inductive GNN models. Kriging convolutional networks (KCN) \cite{appleby2020kriging} is an early method that integrates GNNs into such modeling paradigm, though it is not originally tailored for traffic tasks. Addressing this domain gap, IGNNK \cite{wu2021inductive} is among the earliest inductive GNN approaches tailored for traffic state estimation. It learns generalizable message-passing mechanisms based on network-specific relations (e.g., topology, travel distance) by training on sampled subgraphs to reconstruct masked signals, enabling generalization to unseen nodes. Following this line of research, a series of subsequent studies have made refinements from various aspects, including integrating heterogeneous spatial relations \cite{zheng2023increase}, extending the paradigm to future state forecasting \cite{roth2022forecasting}, mitigating training-inference graph gaps \cite{xu2025kits}, learning adaptive graph structures \cite{wei2024inductive,nie2023towards} or node representations \cite{pmlr-v238-li24b}, modeling spatial heterogeneity via specialized aggregators \cite{zhou2025mogernn}. However, these methods exhibit notable limitations in urban traffic scenarios. This is because urban traffic systems are highly heterogeneous, and inter-node traffic correlations are closely shaped by intrinsic node characteristics and environmental interactions — key factors that cannot be fully captured by purely spatial modeling. Consequently, such methods are primarily observed to be applied to highway scenarios.

Recently emerging LLM-based methods with zero-shot inference capabilities can be broadly categorized into three types. The first type directly leverages the world knowledge of pre-trained LLMs to perform inference via prompt-based interactions with LLMs \cite{xue2023promptcast,Skender2025Investigating,gruver2023large}, a paradigm known as LLM in-context learning \cite{dong2024survey}. The second type exploits the semantic encoding capability of LLMs to encode traffic nodes, with the generated embeddings serving as inputs for subsequent inference models \cite{he2025geolocation}. The third type involves fine-tuning pre-trained base LLMs \cite{Liu2024Spatial-Temporal,Guo2024Towards,Liu2025ST-LLM:}, and such methods are predominantly applied to sequence prediction tasks \cite{Liu2024Spatial-Temporal,Guo2024Towards,Liu2025ST-LLM:}. Nevertheless, all these paradigms suffer from inherent limitations regarding reliability, deployability, and computational consumption. Additionally, existing fine-tuning-based methods rely on windowed observations of unseen nodes for model bootstrapping, which prevents them from achieving strictly zero-shot inference.

\subsection{Metric Learning and its Applications in Transportation}

Metric learning is a fundamental paradigm in machine learning that aims to learn a transformation to a representation or embedding space where distance is in correspondence with a predefined notion of similarity \cite{Rippel2015MetricLW}. Initially, metric learning approaches primarily focused on learning a global Mahalanobis distance matrix, which is mathematically equivalent to finding an optimal linear transformation of the original feature space \cite{kulis2013metric}. However, these traditional linear methods exhibit limited representation capabilities, as they struggle to capture complex, non-linear feature structures inherent in real-world data \cite{kulis2013metric}. To overcome these limitations, deep metric learning has emerged by integrating the metric learning objective with the powerful non-linear transformation capabilities of deep neural networks \cite{kaya2019deep}. It automatically extracts higher-level, highly discriminative feature representations and effectively projects data into a highly discriminative embedding space, improving performance in matching, retrieval, and re-identification tasks.

In the transportation domain, metric learning has been predominantly applied to vehicle re-identification tasks \cite{Yu2021Unsupervised,Tang2017Multi-modal,Chu2019Vehicle}. A small body of research has also integrated metric learning into frameworks for vehicle detection, tracking, and speed measurement within intelligent transportation systems \cite{Li2025A}. Overall, however, its applications to traffic state estimation and prediction remain extremely limited. This is primarily due to the fact that the traditional metric learning framework constitutes a static model, which is incapable of capturing the highly dynamic processes of traffic states. Furthermore, given that previous task settings have largely targeted objects with at least partial observations, the direct adoption of spatiotemporal models has generally proven to be a more effective strategy. 

However, for zero-shot inference tasks where the ineffectiveness of temporal modeling precludes the application of most spatiotemporal models, metric learning demonstrates tremendous potential. By optimizing a task-aligned metric space, it allows the inference paradigm to shift from direct continuous value regression to similarity-based matching (e.g., nearest-neighbor retrieval). This effectively regularizes the output space by anchoring inference to a finite set of observed instances, while providing strong interpretability and supporting computationally efficient retrieval \cite{Khandelwal2019Generalization,Shi2022Nearest,Malkov2016Efficient}. Nevertheless, designing such a framework entails significant challenges, particularly in building the metric space and dynamically capturing traffic node similarities.

\section{Methodology}
\label{sec:methodology}

\subsection{Problem Definition}

Let $\mathcal{V} = \{v_1, v_2, \dots, v_N\}$ denote the set of traffic nodes within an urban traffic network. All nodes are divided into seen nodes $\mathcal{V}_{seen}$ and unseen nodes $\mathcal{V}_{unseen}$, satisfying $\mathcal{V} = \mathcal{V}_{seen} \cup \mathcal{V}_{unseen}$ and $\mathcal{V}_{seen} \cap \mathcal{V}_{unseen} = \emptyset$. For all nodes, static semantic information (publicly accessible) is available (e.g., POI context and road attributes), whereas traffic-state observations are available only for $\mathcal{V}_{seen}$. Under this setting, this study addresses the zero-shot traffic state inference task, where the model is trained exclusively on $\mathcal{V}_{seen}$ and seeks to infer traffic states for $\mathcal{V}_{unseen}$.

To bridge seen and unseen nodes (or domains) under the zero-shot learning setting, this study generates and takes semantic embeddings as node priors, denoted as $\mathbf{e}_i$ for $v_i$. Accordingly, this task can be formulated as: at each time step $t$, given $\mathcal{X}_{seen, t} = \{x_{i, \varepsilon} \mid v_i \in \mathcal{V}_{seen}, \varepsilon \in [t-W+1, t]\}$ which denotes the traffic states of seen nodes within a look-back window of length $W$, the task aims to perform traffic state inference for unseen nodes by:
\begin{equation}
    \hat{x}_{u,t} = f\left(\mathbf{e}_u, \{\mathbf{e}_s\}_{v_s \in \mathcal{V}_{seen}} ,\mathcal{X}_{seen, t}\right), \quad \forall v_u \in \mathcal{V}_{unseen}.
    \end{equation}

\subsection{Framework Overview}

The proposed SDML framework consists of two main parts. The first is node semantic encoding, which yields node embeddings that serve as priors for zero-shot learning. The second part is the proposed dynamic metric learning model, which is trained on seen nodes and achieves traffic state inference for unseen nodes. The overall schematic for each part is illustrated in Fig.~\ref{fig:method_kg} and Fig.~\ref{fig:method_metric}, respectively, and we will elaborate on it in the following sections.

\subsection{Semantic Encoding via LLM-Augmented KG}
\label{method:KG}

\begin{figure}[htbp]
    \centering
    \includegraphics[width=0.90\linewidth]{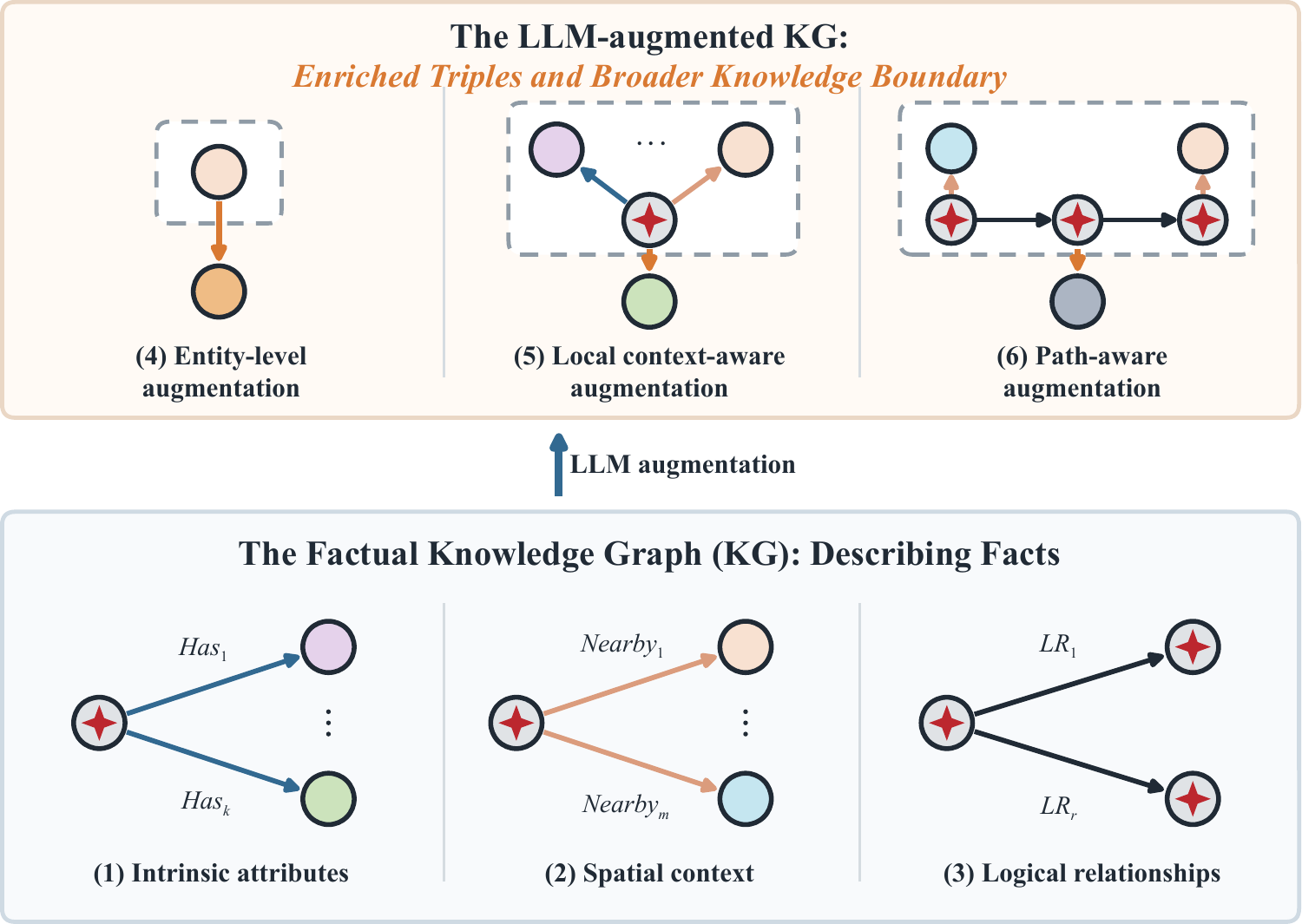}
    \caption{Illustration of the factual KG and its LLM-based augmentation.}
    \label{fig:method_kg}
\end{figure}

As shown in Fig.~\ref{fig:method_kg}, the construction of the LLM-augmented KG consists of two stages: factual KG construction and semantic augmentation. We first construct the factual KG in a top-down manner by manually defining a task-oriented schema and populating it with structured geographic and parking facility data. Let the factual KG be denoted by $\mathcal{G}_{F}=(\mathcal{E}_{F},\mathcal{R}_{F},\mathcal{T}_{F})$, where $\mathcal{E}_{F}$, $\mathcal{R}_{F}$, and $\mathcal{T}_{F}$ denote its entities, relations, and factual triples, respectively. The factual KG mainly includes the following three categories of triples, illustrated in Fig.~\ref{fig:method_kg}:

\begin{itemize}
    \item \textbf{Intrinsic attribute triples.} These triples describe intrinsic properties of traffic nodes, such as road grade. They take the form $(V,\textit{Has}_k,A_k)$, where $V$ denotes the traffic node entity type and $A_k$ denotes an attribute entity type. Note that descriptive details, such as names and coordinates, are retained as attributes of the corresponding entities rather than extracted as separate entity types.

    \item \textbf{Spatial context triples.} These triples characterize the surrounding environmental context of traffic nodes, for example, nearby POIs. They are represented as $(V,\textit{Nearby}_m,C_m)$, where $C_m$ denotes a contextual entity type.

    \item \textbf{Logical relationship triples.} These triples describe structural relationships between traffic nodes, for example, road topology involving directed connectivity. They are represented as $(V,LR_r,V)$, where $LR_r$ denotes a logical relation type.
\end{itemize}

$\textit{Has}_k$ and $\textit{Nearby}_m$ are placeholders for specific attribute and spatial-context relations, respectively. In Fig.~\ref{fig:method_kg}, \textit{Has} and \textit{Nearby} denote these relation families. Details of factual KG construction are provided in Appendix~\ref{app:kg_construction}.

While the factual KG provides a structured knowledge backbone based on objective facts, its knowledge boundary remains limited. We therefore leverage the semantic inference capabilities of LLMs to augment the factual KG to extend its knowledge boundary. To limit task-irrelevant or misleading semantic inferences and mitigate hallucination risks, we constrain LLM-based augmentation through specified factual inputs and predefined output schemas.

Formally, augmentation is expressed as
\[
    f_{\mathrm{LLM}}(\cdot)=\Psi\bigl(\mathrm{LLM}(\Phi(\cdot))\bigr),
\]
where $\Phi(\cdot)$ constructs task-specific prompts from the relevant KG context and entity attributes, and $\Psi(\cdot)$ converts accepted judgments into structured triples. Based on the contextual scope, we distinguish three augmentation levels, corresponding to Fig.~\ref{fig:method_kg}(4)--(6). \textbf{Entity-level augmentation (L1)} leverages individual entities as context to infer high-level semantic attributes. \textbf{Local context-aware augmentation (L2)} uses local sub-KGs centered on selected entities for semantic summarization and latent semantic inference. \textbf{Path-aware augmentation (L3)} uses multi-hop relation paths~\cite{sun2011pathsim} as context to infer higher-order relational semantics beyond individual entities and their local neighborhoods. Table~\ref{tab:llm_kg_semantic_relations} summarizes the principal semantic relations introduced at these levels.

\begin{table*}[t]
    \centering
    \caption{Semantic relations introduced by LLM augmentation.}
    \label{tab:llm_kg_semantic_relations}
    \footnotesize
    \setlength{\tabcolsep}{3pt}
    \renewcommand{\arraystretch}{1.2}
    \begin{tabular}{@{}>{\raggedright\arraybackslash}p{0.12\textwidth}>{\raggedright\arraybackslash}p{0.14\textwidth}>{\raggedright\arraybackslash}p{0.28\textwidth}>{\raggedright\arraybackslash}p{0.40\textwidth}@{}}
        \toprule
        Level / Scenario & Head entity & Relation & Tail entity and example values \\
        \midrule
        L1 / Both & POI & \texttt{has\_functional\_category} & Functional category, e.g., healthcare, transportation, public services, employment and education \\
        L2 / Flow & Road node & \texttt{located\_in\_functional\_area} & Functional area type, e.g., residential, commercial \\
        L2 / Parking & Parking facility & \texttt{has\_potential\_user\_group} & Potential user group, e.g., visitors, residents \\
        L2 / Parking & Parking facility & \texttt{has\_use\_orientation} & Use orientation, e.g., visit-oriented, commute-oriented \\
        L2 / Parking & Parking facility & \texttt{has\_time\_of\_day\_orientation} & Time-of-day orientation, e.g., daytime, nighttime \\
        L2 / Parking & Parking facility & \texttt{has\_turnover\_tendency} & Turnover tendency, e.g., relatively fast, relatively slow \\
        L3 / Flow & Road node & \texttt{has\_network\_role} & Network role, e.g., backbone corridor, local distributor \\
        \bottomrule
    \end{tabular}
    \par\smallskip
    \begin{minipage}{0.98\textwidth}
        \footnotesize
        \textit{Inputs:} L1: native POI types. Flow L2: road attributes and local POI semantics. Parking L2: parking facility information (from official data records) and local POI semantics. Flow L3: directed paths, road attributes, target positions, and functional contexts. L2 builds on L1 augmentation results, and Flow L3 builds on both L1 and L2 augmentation results.
    \end{minipage}
\end{table*}

The accepted semantic triples $\Delta\mathcal{T}_{L}$, together with the additional entities $\Delta\mathcal{E}_{L}$ and relations $\Delta\mathcal{R}_{L}$ they introduce, yield the augmented KG
\[
    \mathcal{G}_{A}=\left(\mathcal{E}_{F}\cup\Delta\mathcal{E}_{L},\mathcal{R}_{F}\cup\Delta\mathcal{R}_{L},\mathcal{T}_{F}\cup\Delta\mathcal{T}_{L}\right).
\]
The augmentation procedure, prompt templates, and KG statistics before and after augmentation are provided in Appendix~\ref{app:kg_construction}.

Compared with representations obtained directly from LLMs, this construction provides explicit, inspectable semantic knowledge with task-aligned boundaries. We then employ ConvE~\cite{dettmers2018convolutional} to derive semantic embeddings of traffic nodes, which serve as priors for the downstream dynamic metric learning model. ConvE is adopted for its expressive nonlinear entity--relation interactions, parameter efficiency, and efficient 1-N scoring, making it suitable for encoding our heterogeneous, multi-relational KG.

\subsection{Gated Embedding Space Conditioning}
\label{sec:gated}

The raw node embeddings pre-trained from the LLM-augmented KG, denoted as $\mathbf{e}_i$ for $v_i$, encode rich semantic priors of nodes. To better adapt these raw embeddings trained for general semantic objectives (e.g., link prediction) to our metric learning model, we introduce a gated embedding space conditioning (GESC) module. This module is specifically designed to: (1) enhance the distinctiveness of the embedding space, enabling it to better suit metric learning and support reliable similarity-based retrieval; and (2) facilitate the extraction of task-relevant informative semantics, thereby mitigating the risk of overfitting to seen nodes.

\begin{figure*}[htbp]
    \centering
    \includegraphics[width=0.95\linewidth]{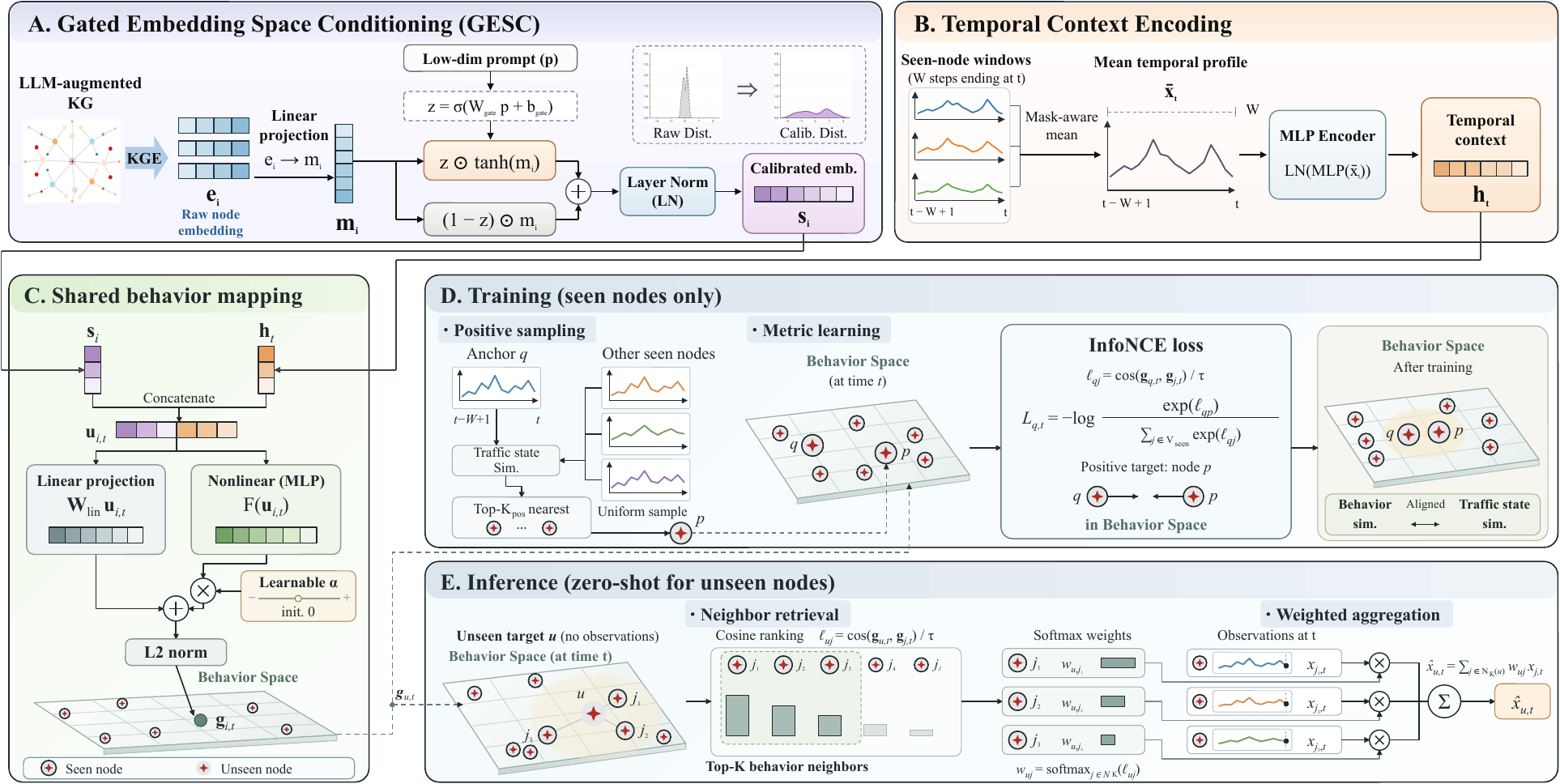}
    \caption{Schematic of the proposed dynamic metric learning model.}
    \label{fig:method_metric}
\end{figure*}

The schematic of the GESC module is shown in Fig.~\ref{fig:method_metric} (A). For the raw embeddings, we first apply a linear projection to perform dimensionality adaptation and initial task alignment:

\begin{equation}
\mathbf{m}_i = \text{Dropout}(\mathbf{W}_{proj}\mathbf{e}_i + \mathbf{b}_{proj}),
\end{equation}
where $\mathbf{m}_i \in \mathbb{R}^{d_{out}}$ denotes the projected representation. This step maps the raw embeddings into a relatively low-dimensional space, which is expected to preliminarily extract task-specific semantic features during training.

To mitigate the risk of over-parameterization and overfitting, GESC employs a low-capacity global modulation mechanism rather than an unconstrained high-capacity transformation. Specifically, we introduce a compact learnable prompt $\mathbf{p} \in \mathbb{R}^{d_p}$ ($d_p \ll d_{out}$) to generate a shared gating vector:

\begin{equation}
\mathbf{z} = \sigma(\mathbf{W}_{gate}\mathbf{p} + \mathbf{b}_{gate}),
\end{equation}
where $\mathbf{z} \in (0,1)^{d_{out}}$ is a globally shared calibration signal. By deriving the gate from a low-dimensional prompt, the adaptation is constrained to a low-rank subspace. This design acts as a structural regularizer, facilitating the model to learn universal calibration patterns that generalize to unseen nodes instead of overfitting to task-irrelevant semantic noise.

The final calibrated representation is obtained through a gated residual fusion operation:

\begin{equation}
\mathbf{s}_i =
\text{LN}\left(
(1-\mathbf{z}) \odot \mathbf{m}_i
+
\mathbf{z} \odot \tanh(\mathbf{m}_i)
\right).
\end{equation}

This formulation performs a residual-style interpolation between the linear projection and its bounded nonlinear counterpart. The $\tanh(\cdot)$ function, combined with a layer normalization (LN), redistributes the concentrated activations to reduce anisotropy and improve discriminability. The gating vector $\mathbf{z}$ adaptively regulates the degree of nonlinear smoothing for each dimension, providing a well-conditioned embedding space for downstream similarity-based modeling.

\subsection{Temporal Context Encoding}
\label{sec:temporal}

The similarity or correlation of traffic states is typically time-varying. To capture this characteristic for more accurate metric learning and dynamic neighbor discovery, we introduce a temporal context encoding module to enable time-conditioned metric learning. 

Instead of directly incorporating time-period-specific parameters, we encode observable traffic states as the temporal context. This approach is, on the one hand, more flexible to adapt to different time divisions and, on the other hand, mitigates the risk of overfitting when data is limited (e.g., the model learning shortcuts related to time parameters). It is worth noting that unseen nodes $v_u \in \mathcal{V}_{unseen}$ lack historical state sequences in zero-shot settings, making it impossible to directly construct node-specific temporal features for these nodes. To maintain consistency of temporal context between training and inference states, we extract a collective temporal trend from the seen nodes as the temporal context.

This module is illustrated in Fig.~\ref{fig:method_metric} (B). Specifically, for each time step within the look-back window $W$ ending at current time $t$, we perform a network-wide aggregation over the seen nodes. A binary mask $m_{i,\varepsilon}\in\{0,1\}$ can be incorporated into this aggregation to accommodate missing observations from seen nodes. During training, the same masking mechanism can also be deliberately applied to provide input regularization. The collective temporal profile
$\bar{\mathbf{x}}_t = [\bar{x}_{t-W+1}, \dots, \bar{x}_{t}]^\top \in \mathbb{R}^W$
is computed as:

\begin{equation}
\bar{x}_{\varepsilon} =
\frac{\sum_{v_i \in \mathcal{V}_{seen}} x_{i,\varepsilon} \cdot m_{i,\varepsilon}}
{\sum_{v_i \in \mathcal{V}_{seen}} m_{i,\varepsilon} + \epsilon_0},
\quad
\varepsilon \in \{t-W+1, \dots, t\},
\end{equation}
where $\epsilon_0$ is a small constant for numerical stability. This vector-based representation preserves the synchronized temporal dynamics of the entire traffic network (e.g., the rising pattern during rush hours), while avoiding the loss of sequential information that would occur if the temporal signal were prematurely collapsed into a scalar statistic.

The collective temporal profile is then encoded into a compact global context representation $\mathbf{h}_t$ through a nonlinear state encoder:

\begin{equation}
\mathbf{h}_t =
\mathbf{W}_{out}
\cdot
\text{LN}
\left(
\text{ReLU}(\mathbf{W}_{in}\bar{\mathbf{x}}_t + \mathbf{b}_{in})
\right)
+
\mathbf{b}_{out},
\end{equation}
where $\mathbf{W}_{in} \in \mathbb{R}^{d_{hid} \times W}$ and
$\mathbf{W}_{out} \in \mathbb{R}^{d_{h} \times d_{hid}}$ denote the input and output projection matrices, respectively. The resulting context vector $\mathbf{h}_t$ captures the temporal context and serves as a shared conditioning signal for all nodes.

\subsection{Time-Conditioned Behavior Representation}
\label{sec:behavior}

The preceding Section.~\ref{sec:gated} and Section.~\ref{sec:temporal} generate node embeddings ($\mathbf{s}_i$ for $v_i$) and the temporal context vector ($\mathbf{h}_t$ at time $t$), which denote the discriminative semantic features (or identity) of nodes and the overall traffic state at the current time, respectively. In this section, we introduce a module that maps $\mathbf{s}_i$ and $\mathbf{h}_t$ to a behavior representation, which characterizes the traffic state behaviors of nodes with distinct semantics under different temporal contexts. It is worth noting that in general metric learning—where only static metric computation is supported—this representation space is commonly referred to as an embedding space \cite{sanakoyeu2021improving,kaya2019deep}. However, to distinguish it from the node semantic embedding space in our work, we specifically term it the behavior space. Thus, this section focuses on generating the time-conditioned behavior representation of nodes.

The schematic of this module is shown in Fig.~\ref{fig:method_metric} (C). Specifically, for node $v_i$ at time $t$, we first concatenate the semantic embedding and the temporal context vector:

\begin{equation}
\mathbf{u}_{i,t} = [\mathbf{s}_i \parallel \mathbf{h}_t],
\end{equation}
where $\mathbf{u}_{i,t}$ denotes the joint feature. The behavior representation $\mathbf{g}_{i,t}$ is then computed through a gated residual projection:

\begin{equation}
\mathbf{g}_{i,t} =
\mathrm{Norm}
\left(
\mathbf{W}_{lin}\mathbf{u}_{i,t}
+
\alpha \cdot
\mathcal{F}(\mathbf{u}_{i,t})
\right),
\label{eq:behavior_function}
\end{equation}
where $\mathbf{W}_{lin}$ represents a linear projection capturing coarse correlations between node semantics and temporal context, and $\mathcal{F}(\cdot)$ denotes a nonlinear residual branch implemented as a multi-layer perceptron. The function $\mathrm{Norm}(\cdot)$ denotes $\ell_2$ normalization, which projects embeddings onto a unit hypersphere to stabilize cosine similarity computations.

The scalar coefficient $\alpha$ is a learnable parameter initialized to zero. This design introduces a progressive residual learning mechanism: during the early stage of training, the projection behaves as a purely linear mapping, providing a stable initialization of the behavior space. As training progresses, the residual branch is gradually activated through the learned scaling factor $\alpha$, allowing the representation to capture more complex nonlinear interactions.

\subsection{Training with Supervised Metric Learning}
\label{sec:training}

To facilitate retrieval-based zero-shot state inference, we train the model with supervised metric learning, which learns the mapping from node embeddings and temporal contexts to behavior representations. Overall, the objective is to let nodes exhibiting similar traffic patterns (within the look-back window) to be embedded closely in the behavior space.

The schematic of this module is shown in Fig.~\ref{fig:method_metric} (D). For each training step, we sample a time slot $t$ and randomly select an anchor node $v_q \in \mathcal{V}_{seen}$, from which a historical state sequence is extracted over a temporal window of length $W$ ending at $t$: 
\begin{equation}
\mathbf{x}_{q,t-W+1:t} \in \mathbb{R}^{W}.
\end{equation}

The similarity in traffic state dynamics between $v_q$ and any candidate node $v_j \in \mathcal{V}_{seen}$ is quantified by the Euclidean distance over the temporal window:

\begin{equation}
\mathcal{D}_t(v_q, v_j)
=
\left\|
\mathbf{x}_{q,t-W+1:t}
-
\mathbf{x}_{j,t-W+1:t}
\right\|_2.
\end{equation}

Meanwhile, in the behavior space, the similarity score between $v_q$ and $v_j$ is defined as:

\begin{equation}
\ell_{qj}^{(t)}
=
\frac{\mathbf{g}_{q,t}^{\top}\mathbf{g}_{j,t}}{\tau},
\end{equation}
where $\tau$ is the temperature parameter. Due to the $\ell_2$ normalization, this score represents a scaled cosine similarity in the behavior space.

Our goal is to align the similarity of nodes in the behavior space and the observed traffic state dynamics. To achieve this, we first identify a time-dependent candidate set $\mathcal{P}_t(v_q)$ by selecting the top-$K_{pos}$ nearest nodes in terms of $\mathcal{D}_t$:
\begin{equation}
\mathcal{P}_t(v_q)
=
\operatorname{Top\text{-}K_{pos}}
\left(
\mathcal{D}_t(v_q, \cdot)
\right).
\end{equation}

These nodes that exhibit similar traffic state dynamics are considered behavioral neighbors of $v_q$ at time $t$. To enhance the robustness of the learned metric, a positive sample (for training) $v_p$ is uniformly sampled from this set: 

\begin{equation}
v_p \sim \operatorname{Uniform}(\mathcal{P}_t(v_q)).
\end{equation}

With the sampled $v_p$, we learn the behavioral mapping (Eq.~\ref{eq:behavior_function}) using an InfoNCE-style contrastive objective over the entire seen node set:
\begin{equation}
\mathcal{L}_{q,t}
=
-\log
\frac{\exp\left(\ell_{qp}^{(t)}\right)}
{\sum_{j \in \mathcal{V}_{seen}} \exp\left(\ell_{qj}^{(t)}\right)}.
\end{equation}

This formulation enforces a global similarity structure, where the anchor node $v_q$ is contrasted against all other nodes, thereby shaping a retrieval-oriented metric space.

The final loss is averaged over the mini-batch:
\begin{equation}
\mathcal{L}
=
\frac{1}{|\mathcal{B}|}
\sum_{(q,t)\in\mathcal{B}}
\mathcal{L}_{q,t}.
\end{equation}

\subsection{Zero-Shot Inference via Similarity-Based Retrieval}
\label{sec:infer_stage}

By aligning the similarity of nodes in the behavior space with the observed traffic state dynamics during training (Section.~\ref{sec:training}), the state of unseen nodes can be inferred in the inference stage: we first retrieve their neighboring seen nodes in the behavior space and then utilize these neighbors' observations.

The process of zero-shot inference is shown in Fig.~\ref{fig:method_metric} (E). For a given time step $t$, we encode the temporal context and produce $\mathbf{h}_t$, which is consistent with the training stage. Then, we compute the behavior representations $\mathbf{g}_{i,t}$ for all nodes.

For each unseen node $v_u$, we retrieve its top-$K$ nearest neighbors from the seen node set $\mathcal{V}_{seen}$ according to similarity in the learned behavior space:
\begin{equation}
\mathcal{N}_K(v_u)
=
\operatorname{Top\text{-}K}
\left(
\mathbf{g}_{u,t}^{\top}\mathbf{g}_{j,t}
\right), \quad v_j \in \mathcal{V}_{seen}.
\end{equation}

The state of node $u$ at time $t$ is then estimated via similarity-based aggregation:
\begin{equation}
\hat{x}_{u,t}
=
\sum_{v_j \in \mathcal{N}_K(v_u)} w_{uj} \, x_{j,t},
\end{equation}
where the weights are defined as: 
\begin{equation}
w_{uj}
=
\frac{\exp\left(\mathbf{g}_{u,t}^{\top}\mathbf{g}_{j,t} / \tau\right)}
{\sum_{k \in \mathcal{N}_K(v_u)} \exp\left(\mathbf{g}_{u,t}^{\top}\mathbf{g}_{k,t} / \tau\right)}.
\end{equation}

\subsection{Complexity Analysis}
\label{sec:complexity}

The computational complexity of the dynamic metric learning model is analyzed in terms of the number of seen nodes $N_{seen}$ and unseen nodes $N_{unseen}$, where $N = N_{seen} + N_{unseen}$. Let $B$ denote the batch size. Network dimensions, the look-back window $W$, and the retrieved neighbor number $K$ are held fixed for this complexity analysis.

\subsubsection{Training Efficiency}
For a batch of $B$ sampled anchor--time pairs, each gradient-update iteration involves temporal context encoding, computation of behavior representations, and similarity computation over the seen nodes. The current implementation also maps the semantic embeddings of all $N$ nodes, giving
\begin{equation}
    T_{train} = O(N + B \cdot N_{seen}).
\end{equation}

\subsubsection{Inference Efficiency}
Given a fixed number of seen nodes, inference maps all $N$ nodes into the behavior space and retrieves $K$ seen neighbors for estimation. The per-time-step complexity of full-network inference is therefore
\begin{equation}
    T_{inf} = O(N_{seen} + N_{unseen}) = O(N).
\end{equation}

\section{Experiments}
\label{sec:experiments}

\subsection{Data Description and Preprocessing}
\label{sec:data_description}
We evaluate the proposed SDML framework on two representative urban traffic state inference tasks: traffic flow and parking vacancy, which respectively describe dynamic vehicle movement and stationary vehicle distribution in urban transportation systems.

\begin{itemize}
    \item The dataset is derived from the UTD19 dataset \cite{loder2019understanding}, containing traffic flow measurements collected in Torino, Italy. It covers the period from September 26, 2016 to October 16, 2016, with a 5-minute temporal resolution. According to data completeness and quality, 64 representative road segments are selected. Following standard practice, we focus on weekday traffic patterns from 07:00 to 20:00, when traffic dynamics are most prominent.
    \item Parking scenario: This dataset is extracted from on-street parking data in Hong Kong \cite{sun2023beyond}, processed into parking vacancy rates (ranging from 0 to 1, where 0 indicates full occupancy). It covers 92 parking facilities from July 28, 2023 to August 31, 2023, with a 20-minute temporal resolution. For consistent evaluation, we use complete 24-hour weekday profiles to retain diverse and distinct diurnal temporal patterns.

\end{itemize}

\begin{figure}[htbp]
    \centering
    \subfloat[Traffic flow scenario]{%
        \includegraphics[width=0.48\linewidth]{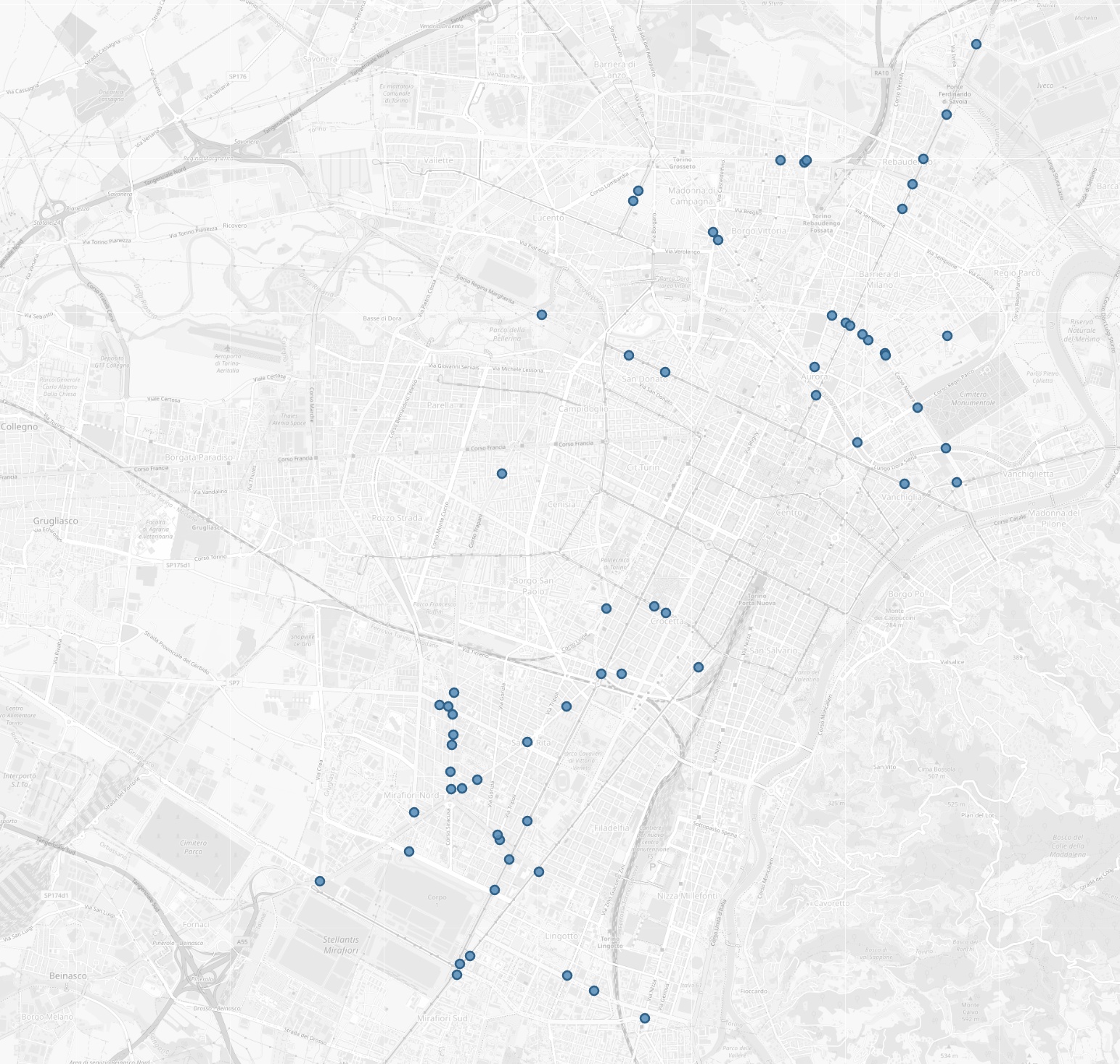}
        \label{fig:flow_nodes_dist}
    }
    \hfill
    \subfloat[Parking scenario]{%
        \includegraphics[width=0.48\linewidth]{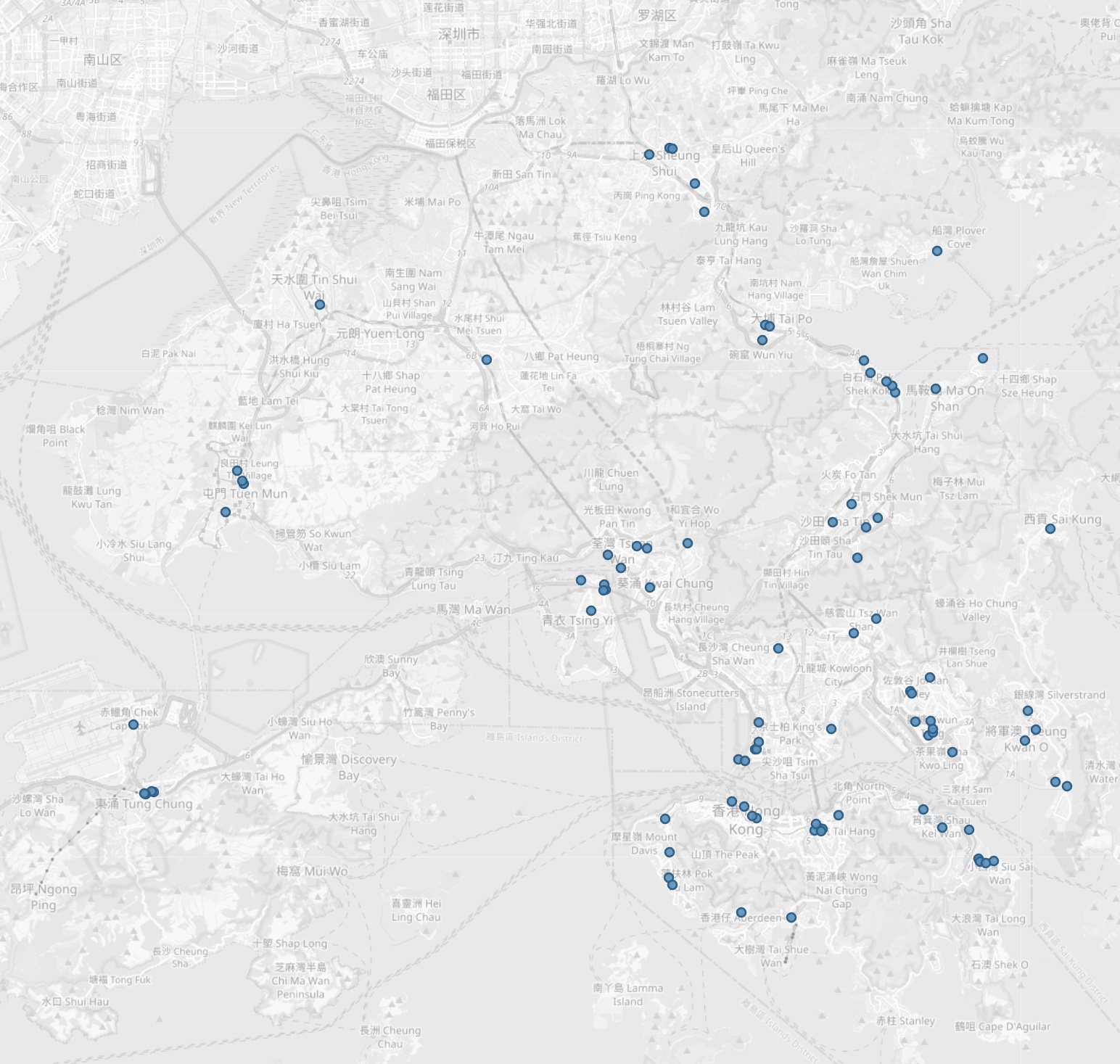}
        \label{fig:parking_nodes_dist}
    }
    \caption{Spatial distribution of traffic nodes: (a) road detectors in Torino and (b) parking facilities in Hong Kong.}
    \label{fig:node_distribution_all}
\end{figure}

The spatial distribution of the 64 road detectors in Torino and the 92 parking facilities in Hong Kong is shown in Fig.~\ref{fig:node_distribution_all}.

For both scenarios, auxiliary contextual data used for knowledge graph construction(e.g., attributes of each node, points of interest (POIs)) are sourced from OpenStreetMap (OSM)\footnote{OpenStreetMap: \href{https://www.openstreetmap.org/}{openstreetmap.org}} and corresponding open data platforms \footnote{Hong Kong Government Open Data: \href{https://data.gov.hk/en-data/dataset/}{data.gov.hk}}.

\subsection{Experimental Settings}

\subsubsection{Baseline methods}
We compare SDML with spatial-prior and LLM-based baseline methods. All methods use traffic-state observations from seen nodes only. For both seen and unseen nodes, spatial-prior methods use geographic information or spatial adjacency matrices, whereas SDML and the LLM-based methods use aligned semantic information, including node attributes and POI context. SDML uses semantic embeddings derived from the LLM-augmented KG, while the LLM-based methods receive corresponding semantic descriptions together with city, date, day of the week, and time of day. Methods using historical observation sequences adopt the same temporal window length as SDML. Methods requiring an explicit neighbor count use the same fixed $K=\lceil0.1N_{\mathrm{seen}}\rceil$ as SDML ($K=6$ and $5$ for traffic flow at 15\% and 30\% missing, and $K=8$ and $6$ for parking at 20\% and 40\% missing, respectively).

Spatial-prior baselines cover classical spatial interpolation, geographically informed regression, and representative inductive GNN models:
\begin{itemize}
\item \textbf{Spatial kNN}: A non-parametric method that averages the current observations of the $K$ spatially nearest seen nodes.
\item \textbf{OKriging}~\cite{cressie2011statistics}: A geostatistical interpolation method based on spatial correlations with seen-node observations.
\item \textbf{XGBoost}~\cite{chen2016xgboost}: A gradient-boosted decision-tree method for regression.
\item \textbf{KCN}~\cite{appleby2020kriging}: A GNN-based spatial interpolation method that performs graph convolutions on local kNN subgraphs to estimate states at unobserved locations.
\item \textbf{IGNNK}~\cite{wu2021inductive}: An inductive GNN that learns transferable message passing through signal reconstruction on randomly sampled subgraphs.
\item \textbf{MoGERNN}~\cite{zhou2025mogernn}: An inductive GNN combining a Mixture of Graph Experts with a recurrent encoder-decoder to forecast traffic states at unobserved locations.
\end{itemize}

For the GNN baselines, adjacency matrices are constructed from pairwise geographic distances. MoGERNN uses a one-step prediction horizon to align its forecasting objective with our state-inference task. XGBoost receives target-node coordinates, distances and relative positions to the $K$ geographically nearest seen nodes, their observation sequences, and local and global observation statistics.

LLM-based methods are evaluated using GPT-6 Luna and Gemini 3.5 Flash with medium reasoning effort under three schemes:
\begin{itemize}
\item \textbf{LLM-based neighborhood selection (LLM-S)}: The LLM selects reference neighbors for each unseen target using the full seen-node context; the selected neighbors' current observations are averaged for inference.
\item \textbf{LLM-based numerical inference (LLM-N)}: The LLM directly produces numerical estimates for unseen nodes using the full seen-node context.
\item \textbf{LLM-based retrieval-augmented generation (LLM-RAG)}: Adapted from~\cite{zhou2025context}, LLM-RAG follows the LLM-N input format for numerical inference, with seen-node context restricted to $K$ neighbors retrieved by embedding cosine similarity.
\end{itemize}

For LLM-RAG, the embedding model and inference LLM are from the same provider (GPT: \texttt{text-\allowbreak{}embedding-\allowbreak{}3-\allowbreak{}large}; Gemini: \texttt{gemini-\allowbreak{}embedding-\allowbreak{}001}). Detailed input and output templates are provided in Appendix~\ref{app:llm_baseline_prompts}.

\subsubsection{Evaluation Metrics}
We use three evaluation metrics for the traffic flow scenario: Mean Absolute Error (MAE), Root Mean Square Error (RMSE), and Mean Absolute Percentage Error (MAPE). For parking, we report only MAE and RMSE because frequent zero-valued states (full occupancy) make MAPE unreliable.

\subsubsection{Experimental Protocol}
We evaluate traffic flow at missing ratios ($|\mathcal{V}_{unseen}|/|\mathcal{V}|$) of 15\% and 30\%, and parking scenario at 20\% and 40\%. Each ratio is evaluated using three different seen/unseen node splits, yielding six splits per scenario and twelve in total. Within each missing-ratio setting, the unseen-node sets are pairwise disjoint, except for Parking at 40\%, where pairwise overlap is unavoidable but the three-way intersection is empty.

For temporal data splitting, we strictly partition the time series into training and test sets: the first 70\% of timestamps are used for model training, while the last 30\% are reserved for evaluation. Importantly, all data from unseen nodes are exclusively used for testing, and never exposed to the model during the training phase.

Spatial kNN, OKriging, and LLM-based methods are evaluated once per split (they do not involve seed-dependent model training). All remaining methods use the same ten random seeds within each split. Model-specific hyperparameters and training epochs (boosting rounds for XGBoost) are selected once for each node split through grid search with node-wise and temporal validation on seen-node training data. Selection minimizes the mean validation MAE across held-out node subsets and repeated training runs. The selected settings are then fixed for testing.

\subsection{Results and Analysis}

Table~\ref{tab:main_results} reports the results as means and standard deviations, which shows that SDML outperforms classical spatial methods, advanced inductive GNNs, and LLM-based baselines on both traffic flow and parking vacancy tasks.

\begin{figure}[ht]
    \centering
    \captionsetup[subfloat]{farskip=0pt}
    \includegraphics[width=0.92\linewidth]{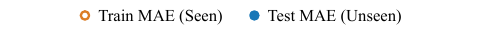}
    \par\vspace{2pt}
    \subfloat[Traffic flow scenario]{%
        \includegraphics[width=0.564\linewidth]{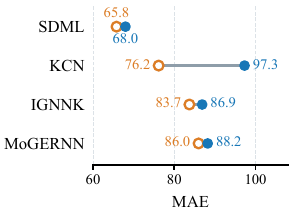}%
        \label{fig:flow_performance}%
    }\hfill%
    \subfloat[Parking scenario]{%
        \includegraphics[width=0.416\linewidth]{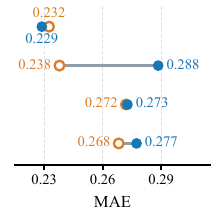}%
        \label{fig:parking_performance}%
    }
    \caption{Case studies of training and test MAE in late-stage training: (a) traffic flow (15\% missing) and (b) parking (40\% missing).}
    \label{fig:performance_comparison}
\end{figure}

Despite their reported effectiveness in highway scenarios, spatial-prior inductive GNNs show limited performance in our urban traffic scenarios. As shown in Fig.~\ref{fig:performance_comparison}, we identify two typical patterns of underperformance in these methods (with tuned hyperparameters). First, training performance improves but eventually plateaus at a relatively limited level (e.g., IGNNK and MoGERNN in the illustrated cases), suggesting that spatial priors alone may not adequately capture urban traffic-state relationships. Second, even when training performance is relatively strong, pronounced training--test gaps can persist (e.g., KCN in the illustrated cases), suggesting limited generalization of learned spatial associations to unseen nodes.

LLM-based methods achieve competitive performance in the parking scenario. However, LLM-based inference can involve substantial computational and operational costs, including resource demands for local deployment and costs for API-based access. In our experiments, LLM-based inference was observed higher inference latency than SDML (median response times of 21.2 s and 5.1 s per API call for GPT-6 Luna and Gemini 3.5 Flash, respectively), with possible failures to follow output instructions triggering repeated requests that further increase costs and reduce operational reliability.

\begin{table*}[!t]
\centering
\caption{Performance comparison for zero-shot urban traffic state inference on traffic flow and parking scenarios.}
\label{tab:main_results}
\small
\renewcommand{\arraystretch}{1.14}
\setlength{\tabcolsep}{3pt}
\begin{tabular*}{\textwidth}{@{\extracolsep{\fill}}lrrr@{\hspace{14pt}}rrr@{}}
\toprule
 & \multicolumn{3}{c}{\textbf{Traffic Flow: 15\% Missing}} & \multicolumn{3}{c}{\textbf{Traffic Flow: 30\% Missing}} \\
\cmidrule(lr){2-4} \cmidrule(lr){5-7}
\textbf{Methods} & MAE & MAPE (\%) & RMSE & MAE & MAPE (\%) & RMSE \\
\midrule
Spatial kNN & $88.69\,\pm\,7.43$ & $24.63\,\pm\,2.47$ & $110.48\,\pm\,8.90$ & $88.56\,\pm\,6.29$ & $28.74\,\pm\,4.76$ & $110.06\,\pm\,5.14$ \\
OKriging & $78.61\,\pm\,1.98$ & $22.96\,\pm\,2.54$ & $99.86\,\pm\,2.47$ & $80.86\,\pm\,4.76$ & $26.28\,\pm\,4.27$ & $101.94\,\pm\,4.15$ \\
XGBoost & $82.77\,\pm\,7.67$ & $23.92\,\pm\,1.86$ & $102.34\,\pm\,8.45$ & $88.26\,\pm\,6.09$ & $29.11\,\pm\,5.18$ & $109.38\,\pm\,5.06$ \\
KCN & $92.06\,\pm\,5.54$ & $27.55\,\pm\,4.92$ & $115.53\,\pm\,7.96$ & $86.42\,\pm\,8.02$ & $28.39\,\pm\,5.38$ & $107.38\,\pm\,7.19$ \\
IGNNK & $81.56\,\pm\,1.35$ & $23.67\,\pm\,1.56$ & $102.30\,\pm\,1.68$ & $85.45\,\pm\,6.90$ & $28.50\,\pm\,5.37$ & $105.39\,\pm\,4.94$ \\
MoGERNN & $82.10\,\pm\,2.22$ & $23.49\,\pm\,1.18$ & $103.47\,\pm\,2.58$ & $87.60\,\pm\,2.99$ & $27.88\,\pm\,4.10$ & $108.87\,\pm\,3.03$ \\
\midrule
GPT-6 Luna-S & $82.41\,\pm\,7.66$ & $23.53\,\pm\,3.87$ & $104.66\,\pm\,7.61$ & $87.79\,\pm\,5.63$ & $28.49\,\pm\,3.80$ & $109.41\,\pm\,4.85$ \\
GPT-6 Luna-N & $77.10\,\pm\,8.92$ & $22.68\,\pm\,4.47$ & $98.37\,\pm\,10.11$ & $82.12\,\pm\,4.50$ & $27.25\,\pm\,3.22$ & $107.43\,\pm\,4.95$ \\
GPT-6 Luna-RAG & $79.30\,\pm\,9.90$ & $23.74\,\pm\,3.20$ & $99.56\,\pm\,10.20$ & $82.90\,\pm\,4.25$ & $27.05\,\pm\,3.13$ & $103.53\,\pm\,4.97$ \\
Gemini 3.5 Flash-S & $82.75\,\pm\,9.78$ & $23.77\,\pm\,3.71$ & $104.22\,\pm\,9.94$ & $86.55\,\pm\,6.70$ & $28.37\,\pm\,4.13$ & $108.05\,\pm\,6.51$ \\
Gemini 3.5 Flash-N & $78.55\,\pm\,9.87$ & $22.82\,\pm\,3.77$ & $99.60\,\pm\,8.75$ & $85.89\,\pm\,5.10$ & $27.36\,\pm\,2.27$ & $108.23\,\pm\,6.72$ \\
Gemini 3.5 Flash-RAG & $80.12\,\pm\,5.91$ & $23.17\,\pm\,2.48$ & $105.00\,\pm\,6.83$ & $85.68\,\pm\,7.79$ & $27.48\,\pm\,3.10$ & $107.07\,\pm\,9.29$ \\
\midrule
\rowcolor{gray!15}
\textbf{SDML (Ours)} & $\boldsymbol{71.13\,\pm\,5.35}$ & $\boldsymbol{20.65\,\pm\,2.16}$ & $\boldsymbol{89.80\,\pm\,6.44}$ & $\boldsymbol{75.44\,\pm\,1.68}$ & $\boldsymbol{24.50\,\pm\,1.03}$ & $\boldsymbol{97.94\,\pm\,2.25}$ \\
\bottomrule
\end{tabular*}

\par\vspace{1.4ex}
\begin{tabular*}{\textwidth}{@{\extracolsep{\fill}}lrr@{\hspace{14pt}}rr@{}}
\toprule
 & \multicolumn{2}{c}{\textbf{Parking Vacancy: 20\% Missing}} & \multicolumn{2}{c}{\textbf{Parking Vacancy: 40\% Missing}} \\
\cmidrule(lr){2-3} \cmidrule(lr){4-5}
\textbf{Methods} & MAE & RMSE & MAE & RMSE \\
\midrule
Spatial kNN & $0.236\,\pm\,0.027$ & $0.292\,\pm\,0.033$ & $0.266\,\pm\,0.009$ & $0.325\,\pm\,0.014$ \\
OKriging & $0.254\,\pm\,0.017$ & $0.334\,\pm\,0.017$ & $0.260\,\pm\,0.011$ & $0.325\,\pm\,0.017$ \\
XGBoost & $0.243\,\pm\,0.015$ & $0.307\,\pm\,0.028$ & $0.270\,\pm\,0.019$ & $0.335\,\pm\,0.024$ \\
KCN & $0.240\,\pm\,0.022$ & $0.284\,\pm\,0.029$ & $0.265\,\pm\,0.007$ & $0.315\,\pm\,0.013$ \\
IGNNK & $0.245\,\pm\,0.020$ & $0.283\,\pm\,0.022$ & $0.257\,\pm\,0.005$ & $0.313\,\pm\,0.009$ \\
MoGERNN & $0.236\,\pm\,0.014$ & $0.278\,\pm\,0.018$ & $0.268\,\pm\,0.012$ & $0.314\,\pm\,0.016$ \\
\midrule
GPT-6 Luna-S & $0.218\,\pm\,0.007$ & $0.277\,\pm\,0.013$ & $0.254\,\pm\,0.004$ & $0.318\,\pm\,0.005$ \\
GPT-6 Luna-N & $0.219\,\pm\,0.013$ & $0.281\,\pm\,0.024$ & $0.244\,\pm\,0.003$ & $0.322\,\pm\,0.001$ \\
GPT-6 Luna-RAG & $0.212\,\pm\,0.018$ & $0.269\,\pm\,0.030$ & $0.246\,\pm\,0.008$ & $0.314\,\pm\,0.005$ \\
Gemini 3.5 Flash-S & $0.226\,\pm\,0.003$ & $0.282\,\pm\,0.006$ & $0.269\,\pm\,0.003$ & $0.334\,\pm\,0.005$ \\
Gemini 3.5 Flash-N & $0.244\,\pm\,0.026$ & $0.323\,\pm\,0.031$ & $0.283\,\pm\,0.014$ & $0.370\,\pm\,0.017$ \\
Gemini 3.5 Flash-RAG & $0.229\,\pm\,0.016$ & $0.287\,\pm\,0.020$ & $0.254\,\pm\,0.011$ & $0.324\,\pm\,0.019$ \\
\midrule
\rowcolor{gray!15}
\textbf{SDML (Ours)} & $\boldsymbol{0.190\,\pm\,0.012}$ & $\boldsymbol{0.244\,\pm\,0.021}$ & $\boldsymbol{0.231\,\pm\,0.005}$ & $\boldsymbol{0.290\,\pm\,0.007}$ \\
\bottomrule
\end{tabular*}

\vspace{0.6em}
\parbox{\textwidth}{\footnotesize
\textit{Note:} Results are reported as the mean and standard deviation across three splits. The best results are highlighted in \textbf{bold} with a gray background.
Two-sided paired $t$-tests yielded Holm-adjusted $p<0.05$, with the largest adjusted $p$-value of $0.0114$ for MAE against OKriging in traffic flow at 30\% missing (split--seed pairs). HAC tests on timestamp-level error differences with a two-hour lag yielded a maximum $p$-value of $0.0365$ for MAE against GPT-6 Luna-RAG in parking at 20\% missing.
}
\end{table*}

\subsection{Ablation Studies}
\label{sec:ablation_studies}

Table~\ref{tab:ablation_results} separates the contributions of semantic representations, the metric-learning architecture, and core components.

\subsubsection{Impact of LLM-augmented KG-based node representations}

We first retain the SDML architecture and progressively remove KG augmentation levels, then replace our representations with LLM-based embeddings. As shown in Table~\ref{tab:ablation_results}, performance degrades as augmentation levels are progressively removed, supporting the contribution of each level and the utility of the augmented knowledge for traffic-state inference. Direct LLM embeddings generally lead to poorer performance than our representations, further highlighting the effectiveness of our LLM-augmented KG-based representations.

\subsubsection{Effectiveness of the proposed model architecture}

To isolate the architectural contribution, We use our semantic representations to construct adjacency matrices for KCN, IGNNK, and MoGERNN (nonnegative cosine similarity with diagonal entries set to 1). Under this shared semantic prior, SDML still achieves the best performance, supporting the effectiveness of the proposed metric-learning architecture. Additional comparisons with LLM-based semantic adjacency matrices are reported in Appendix~\ref{app:llm_embedding_frameworks}.

\subsubsection{Effectiveness of core components}
Finally, we ablate the core components, including GESC and the progressive coefficient (fixed at $\alpha=1$ for ablation). As shown in Table~\ref{tab:ablation_results}, these ablations degrade performance, supporting the contribution of each component.

\begin{table*}[!t]
\centering
\caption{Ablation study of SDML.}
\label{tab:ablation_results}
\footnotesize
\renewcommand{\arraystretch}{1.13}
\setlength{\tabcolsep}{4pt}
\begin{tabularx}{\textwidth}{@{}l*{6}{>{\centering\arraybackslash}X}@{}}
\toprule
\multicolumn{7}{c}{\textbf{Traffic flow}} \\
\addlinespace[2pt]
 & \multicolumn{3}{c}{\textbf{15\% missing}} & \multicolumn{3}{c}{\textbf{30\% missing}} \\
\cmidrule(lr){2-4}\cmidrule(lr){5-7}
\textbf{Variant} & MAE & MAPE (\%) & RMSE & MAE & MAPE (\%) & RMSE \\
\midrule
\rowcolor{gray!15}
\textbf{SDML (Full)} & $\boldsymbol{71.13 \pm 5.35}$ & $\boldsymbol{20.65 \pm 2.16}$ & $\boldsymbol{89.80 \pm 6.44}$ & $\boldsymbol{75.44 \pm 1.68}$ & $\boldsymbol{24.50 \pm 1.03}$ & $97.94 \pm 2.25$ \\
\addlinespace[2pt]
\multicolumn{7}{l}{\textit{KG augmentation} (progressively remove augmentation levels while retaining the SDML architecture)} \\
w/o L3 & $77.73 \pm 6.33$ & $22.04 \pm 2.89$ & $94.98 \pm 8.32$ & $79.90 \pm 3.37$ & $25.98 \pm 2.47$ & $100.47 \pm 2.97$ \\
w/o (L2+L3) & $80.04 \pm 6.21$ & $23.06 \pm 2.75$ & $101.85 \pm 7.64$ & $80.17 \pm 0.98$ & $26.68 \pm 2.19$ & $106.06 \pm 0.74$ \\
Factual KG & $81.06 \pm 5.05$ & $23.61 \pm 1.16$ & $102.74 \pm 7.46$ & $84.56 \pm 3.76$ & $27.27 \pm 3.26$ & $106.36 \pm 2.89$ \\
\addlinespace[2pt]
\multicolumn{7}{l}{\textit{Semantic representation} (replace our representations with the listed LLM embeddings; retain the SDML architecture)} \\
Qwen3-Embedding-8B & $83.03 \pm 7.29$ & $24.46 \pm 2.90$ & $103.56 \pm 7.60$ & $83.97 \pm 4.28$ & $27.50 \pm 3.51$ & $104.55 \pm 4.32$ \\
gemini-embedding-001 & $85.67 \pm 7.91$ & $24.81 \pm 2.72$ & $107.00 \pm 9.12$ & $87.10 \pm 3.38$ & $28.12 \pm 2.57$ & $109.21 \pm 5.09$ \\
text-embedding-3-large & $80.86 \pm 5.50$ & $23.98 \pm 2.46$ & $101.06 \pm 6.18$ & $87.22 \pm 7.52$ & $28.13 \pm 1.78$ & $108.87 \pm 9.08$ \\
\addlinespace[2pt]
\multicolumn{7}{l}{\textit{Architecture substitution} (construct semantic adjacency matrices from our semantic representations for the listed models)} \\
KCN & $73.71 \pm 8.02$ & $21.38 \pm 1.99$ & $91.92 \pm 9.25$ & $78.87 \pm 4.97$ & $25.82 \pm 4.21$ & $\boldsymbol{97.80 \pm 3.95}$ \\
IGNNK & $78.74 \pm 4.31$ & $22.75 \pm 0.81$ & $98.80 \pm 5.27$ & $84.17 \pm 7.98$ & $28.16 \pm 5.63$ & $104.11 \pm 6.52$ \\
MoGERNN & $80.56 \pm 3.36$ & $23.00 \pm 1.09$ & $101.52 \pm 3.69$ & $86.54 \pm 2.75$ & $27.13 \pm 3.55$ & $107.76 \pm 3.88$ \\
\addlinespace[2pt]
\multicolumn{7}{l}{\textit{Core components} (remove GESC and/or fix $\alpha$ in SDML)} \\
w/o GESC & $73.48 \pm 6.27$ & $21.33 \pm 2.59$ & $92.38 \pm 7.95$ & $81.08 \pm 1.64$ & $25.78 \pm 1.17$ & $102.75 \pm 1.95$ \\
Fixed $\alpha=1$ & $71.81 \pm 6.11$ & $20.92 \pm 2.48$ & $90.55 \pm 7.62$ & $79.00 \pm 1.04$ & $24.99 \pm 1.21$ & $99.77 \pm 1.40$ \\
w/o GESC, fixed $\alpha=1$ & $73.85 \pm 5.34$ & $21.48 \pm 2.62$ & $92.97 \pm 6.44$ & $79.23 \pm 3.74$ & $24.99 \pm 1.74$ & $100.33 \pm 4.77$ \\
\bottomrule
\end{tabularx}
\par\vspace{7pt}
\begin{tabularx}{\textwidth}{@{}l*{4}{>{\centering\arraybackslash}X}@{}}
\toprule
\multicolumn{5}{c}{\textbf{Parking}} \\
\addlinespace[2pt]
& \multicolumn{2}{c}{\textbf{20\% missing}} & \multicolumn{2}{c}{\textbf{40\% missing}} \\
\cmidrule(lr){2-3}\cmidrule(lr){4-5}
\textbf{Variant} & MAE & RMSE & MAE & RMSE \\
\midrule
\rowcolor{gray!15}
\textbf{SDML (Full)} & $\boldsymbol{0.190 \pm 0.012}$ & $\boldsymbol{0.244 \pm 0.021}$ & $\boldsymbol{0.231 \pm 0.005}$ & $\boldsymbol{0.290 \pm 0.007}$ \\
\addlinespace[2pt]
\multicolumn{5}{l}{\textit{KG augmentation} (progressively remove augmentation levels while retaining the SDML architecture)} \\
w/o L2 & $0.209 \pm 0.004$ & $0.262 \pm 0.011$ & $0.240 \pm 0.005$ & $0.302 \pm 0.007$ \\
Factual KG & $0.218 \pm 0.008$ & $0.266 \pm 0.011$ & $0.245 \pm 0.002$ & $0.302 \pm 0.009$ \\
\addlinespace[2pt]
\multicolumn{5}{l}{\textit{Semantic representation} (replace our representations with the listed LLM embeddings; retain the SDML architecture)} \\
Qwen3-Embedding-8B & $0.234 \pm 0.023$ & $0.296 \pm 0.030$ & $0.247 \pm 0.007$ & $0.305 \pm 0.007$ \\
gemini-embedding-001 & $0.217 \pm 0.009$ & $0.269 \pm 0.013$ & $0.252 \pm 0.005$ & $0.309 \pm 0.006$ \\
text-embedding-3-large & $0.236 \pm 0.021$ & $0.297 \pm 0.030$ & $0.246 \pm 0.003$ & $0.306 \pm 0.002$ \\
\addlinespace[2pt]
\multicolumn{5}{l}{\textit{Architecture substitution} (construct semantic adjacency matrices from our semantic representations for the listed models)} \\
KCN & $0.231 \pm 0.006$ & $0.266 \pm 0.004$ & $0.243 \pm 0.012$ & $0.297 \pm 0.009$ \\
IGNNK & $0.240 \pm 0.020$ & $0.279 \pm 0.017$ & $0.251 \pm 0.005$ & $0.298 \pm 0.006$ \\
MoGERNN & $0.233 \pm 0.015$ & $0.278 \pm 0.016$ & $0.267 \pm 0.014$ & $0.315 \pm 0.016$ \\
\addlinespace[2pt]
\multicolumn{5}{l}{\textit{Core components} (remove GESC and/or fix $\alpha$ in SDML)} \\
w/o GESC & $0.201 \pm 0.020$ & $0.259 \pm 0.028$ & $0.238 \pm 0.005$ & $0.300 \pm 0.007$ \\
Fixed $\alpha=1$ & $0.191 \pm 0.015$ & $0.245 \pm 0.024$ & $0.234 \pm 0.006$ & $0.293 \pm 0.009$ \\
w/o GESC, fixed $\alpha=1$ & $0.199 \pm 0.018$ & $0.259 \pm 0.027$ & $0.237 \pm 0.004$ & $0.299 \pm 0.007$ \\
\bottomrule
\end{tabularx}
\par\vspace{7pt}
\begin{minipage}{\textwidth}
\footnotesize\textit{Note:} Results are mean $\pm$ standard deviation across three splits. LLM embeddings (e.g., gemini-embedding-001) are obtained via official embedding APIs using semantic information aligned with our KG as input. SDML (Full) refers to the complete model with L1+L2+L3 augmentation for traffic flow and L1+L2 augmentation for parking. Best values are bold.
\end{minipage}
\end{table*}

\subsection{Parameter Sensitivity Analysis}
\begin{figure}[ht]
    \centering
    \includegraphics[width=\linewidth]{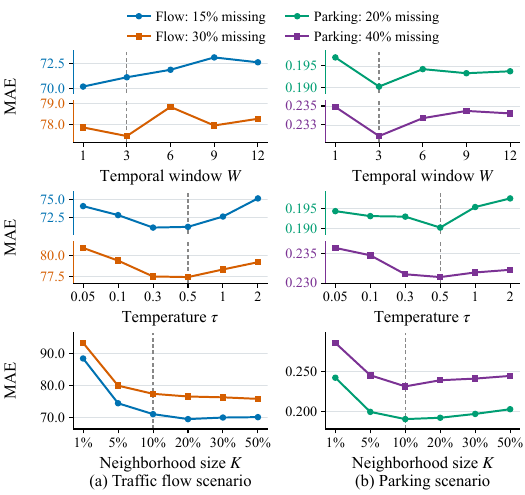}
    \caption{Parameter sensitivity analysis of SDML.}
    \label{fig:parameter_sensitivity}
\end{figure}

To investigate the parameter robustness of the proposed SDML framework, we conduct sensitivity experiments on three key hyperparameters: the temporal look-back window \(W\), the temperature coefficient \(\tau\) in the contrastive loss, and the neighborhood size \(K\). Fig.~\ref{fig:parameter_sensitivity} reports mean MAE across three splits, each averaged over ten training seeds and dashed vertical lines mark the default settings.

Regarding the temporal window size \(W\), \(W=3\) achieves the lowest mean MAE in three of the four settings, while \(W=1\) performs slightly better for traffic flow at 15\% missing. Larger windows offer no consistent improvement, supporting the selected temporal window for traffic state neighbor matching in our tasks.

For the temperature parameter $\tau$, performance remains relatively stable around $0.3$--$0.5$, whereas very small or large values generally increase MAE. This supports the common setting $\tau=0.5$ across both scenarios.

Regarding the neighborhood size \(K\), the 10\% setting achieves the lowest mean MAE in the parking scenario. For the traffic flow scenario, larger neighborhoods provide further improvements, but the gains are limited. Considering both performance and neighbor aggregation cost, these results support the selected 10\% setting as a reasonable trade-off.

\subsection{Computational Efficiency Evaluation}

To evaluate the computational efficiency of the proposed SDML framework, we conduct experiments on both training efficiency and inference speed. All experiments are conducted on a server equipped with an AMD Ryzen\textsuperscript{TM} 9 7950X CPU and an NVIDIA RTX 4070Ti Super GPU (16GB VRAM).

\subsubsection{Training Efficiency}
With the batch size $B=512$ and temporal window $W=3$, the average latency of one full training iteration is 9.93\,ms for $N_{\text{seen}}=2000$.

\subsubsection{Inference Efficiency}
\begin{figure}[ht]
    \centering
    \includegraphics[width=1\linewidth]{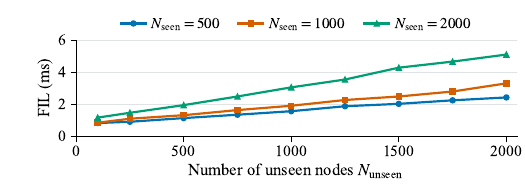}
    \caption{Inference efficiency evaluation of the proposed SDML framework.}
    \label{fig:computing_perf}
\end{figure}

For inference, we measure the Full-Network Inference Latency (FIL), which denotes the time to infer traffic states for all unseen nodes at one time step.
We test $N_{\text{seen}}\in\{500,1000,2000\}$ and vary $N_{\text{unseen}}$ from 100 to 2000. As shown in Fig.~\ref{fig:computing_perf}, the FIL ranges from 0.83 to 5.11\,ms across the tested configurations.

\FloatBarrier
\subsection{Insights into Neighbor Retrieval}

\subsubsection{Retrieved-Neighbor Comparison}

\begin{figure}[!htbp]
    \centering
    \includegraphics[width=\linewidth]{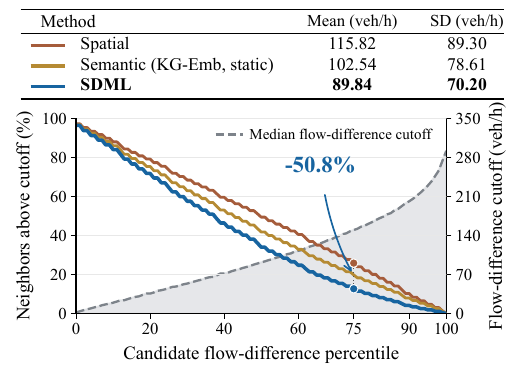}
    \caption{Retrieved-neighbor comparison in an illustrative traffic flow case (15\% missing). The upper summary reports the mean and standard deviation (SD) of absolute neighbor--target flow differences. Colored curves show selected-neighbor proportions above percentile cutoffs computed from all Seen candidates for each target and time (left axis); the gray curve shows the median corresponding absolute cutoff (right axis).}
    \label{fig:neighborhood_quality}
\end{figure}

To understand the performance gains from neighbor selection, Fig.~\ref{fig:neighborhood_quality} examines an illustrative Torino traffic flow case with 15\% missing nodes. The figure shows that neighbors retrieved using static KG-based semantic representations have traffic states closer to those of the target nodes than spatially selected neighbors. SDML further improves this alignment, reducing both the mean and standard deviation of absolute neighbor--target flow differences.

More importantly, the curves show that SDML suppresses strongly mismatched neighbors. The proportion selected from the most dissimilar candidate quartile falls from 25.91\% for Spatial to 12.75\% for SDML, a 50.8\% relative reduction. As the gray cutoff curve illustrates, these candidates have particularly large flow discrepancies, making their exclusion important for the reliability of the retrieved references.

It should be noted that absolute retrieval accuracy remains limited despite improvements over Spatial. Specifically, Recall@5 reaches only 16.65\% for traffic flow and 13.03\% for parking (Spatial: 11.26\% and 10.65\%, respectively), indicating that precisely identifying the closest neighbors remains challenging. Overall, SDML improves neighbor--target traffic-state alignment, particularly by suppressing severe mismatches, thereby providing more reliable neighbors for inference.

\subsubsection{Neighbor Identification and Temporal Adaptation}

We further illustrate two capabilities of SDML: identifying geographically distant neighbors with similar traffic states and adapting neighbor selection to temporal context.

\begin{figure}[!t]
    \centering
    \includegraphics[width=\linewidth]{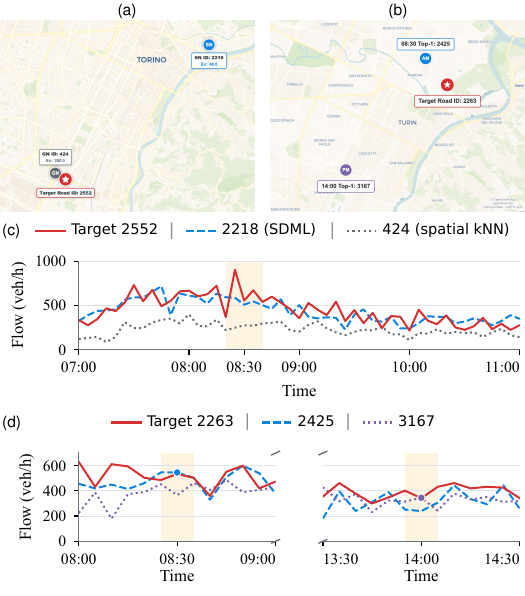}
    \caption{Neighbor identification beyond spatial proximity and over time. (a,c) Map and traffic flow sequences comparing SDML with spatial kNN. (b,d) Map and traffic flow sequences showing time-varying SDML Top-1 neighbors. Shading marks the retrieval times.}
    \label{fig:case_study_combined}
\end{figure}

The two traffic flow case studies in Fig.~\ref{fig:case_study_combined} provide concrete illustrations of these capabilities.
Given that spatial proximity does not necessarily imply urban traffic-state similarity, Fig.~\ref{fig:case_study_combined}(a,c) illustrates SDML's ability to go beyond spatial proximity and identify neighbors that are spatially distant yet exhibit traffic states similar to those of the target.  Fig.~\ref{fig:case_study_combined}(b,d) illustrates SDML's ability to adapt neighbor selection to changing temporal contexts, identifying different neighbors whose traffic states better align with those of the target at the corresponding times.

\begin{figure}[!htbp]
    \centering
    \captionsetup[subfloat]{farskip=0pt}
    \includegraphics[width=\linewidth]{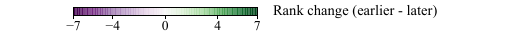}
    \par
    \subfloat[Traffic flow scenario]{%
        \includegraphics[width=0.48\linewidth]{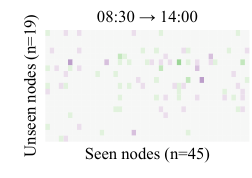}
        \label{fig:manifold_flow}
    }\hfill
    \subfloat[Parking scenario]{%
        \includegraphics[width=0.48\linewidth]{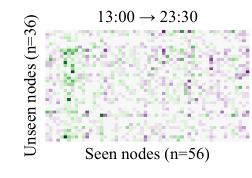}
        \label{fig:manifold_parking}
    }
    \caption{Illustrative neighbor rank shifts across temporal contexts. }
    \label{fig:manifold_evolution_all}
\end{figure}

Fig.~\ref{fig:manifold_evolution_all} provides a broader view of temporal adaptation by showing changes in neighbor rankings for all unseen nodes between two selected times of day in each scenario. With model parameters fixed, the rankings change across temporal contexts, demonstrating SDML's ability to dynamically adjust node similarities and neighborhood selection. The comparison with static KG-based retrieval in Fig.~\ref{fig:neighborhood_quality} further supports the benefit of this dynamic capability for selecting neighbors with similar traffic states.

\section{Conclusion}
\label{sec:conclusion}

This study proposes SDML, a novel framework to tackle zero-shot urban traffic state inference. The framework features two core innovations: (1) modeling traffic nodes as semantic entities via an LLM-augmented KG to capture heterogeneous context-driven urban traffic correlations beyond spatial proximity; and (2) a novel model architecture that enables dynamic metric learning across temporal contexts, supporting accurate and time-adaptive modeling of node-wise traffic state similarity. Validated on real-world urban traffic flow and parking datasets, SDML demonstrates remarkable superiority. First, SDML consistently surpasses all baselines. Second, ablation studies demonstrate the effectiveness of core modules and designs, including LLM-based semantic augmentation for KG construction and the dynamic metric learning model architecture. Third, neighbor analyses show improved neighbor--target traffic-state alignment and fewer severe mismatches, alongside SDML's ability to identify spatially distant yet traffic-similar nodes and dynamically adapt neighbor selection across temporal contexts. Beyond these performance advantages, the lightweight design of SDML also delivers high computational efficiency, maintaining millisecond-level inference latency even in settings involving thousands of traffic nodes. Looking ahead, future work will primarily focus on extending the SDML framework to cross-city zero-shot inference, exploring the potential of utilizing LLM-augmented semantic priors to achieve seamless knowledge transfer across entirely distinct urban environments without retraining.

\appendices
\begingroup
\section{KG Construction, Augmentation Prompts, and Statistics}
\label{app:kg_construction}

\subsection{Factual KG Construction}
\label{app:kg_factual}

This section details the factual KG construction introduced in Section~\ref{method:KG}. We construct the factual KGs using a widely adopted top-down approach, with a task-oriented schema specifying entity types, relations, and attributes \cite{li2022potential}. In our study, POI information and native types are obtained from OSM. Road attributes for the traffic flow scenario are obtained from the publicly available data provided with UTD19~\cite{loder2019understanding}, while parking facility attributes are obtained from the Hong Kong Government Open Data platform introduced in Section~\ref{sec:data_description}. These source data are organized according to this schema to populate the factual KGs. Table~\ref{tab:factual_kg_schema_appendix} summarizes the triple types used in the factual KGs.

\begin{table*}[!b]
    \centering
    \caption{Factual KG schemas for the Flow and Parking scenarios.}
    \label{tab:factual_kg_schema_appendix}
    \footnotesize
    \setlength{\tabcolsep}{3pt}
    \renewcommand{\arraystretch}{1.12}
    \begin{tabular*}{\textwidth}{@{\extracolsep{\fill}}lllll@{}}
        \toprule
        Scenario & Description & Head entity & Relation & Tail entity \\
        \midrule
        Flow & The road node has the specified road grade. & Road node & \texttt{has\_road\_grade} & Road grade \\
        & The road node has the specified number of lanes. & Road node & \texttt{has\_lane\_number} & Lane number \\
        & The road node is near the POI. & Road node & \texttt{nearby\_poi} & POI \\
        & Represents downstream relationships between roads. & Road node & \texttt{forward\_rel} & Road node \\
        & The POI belongs to a specific POI type (from OSM). & POI & \texttt{is\_a\_poi\_type} & POI type \\
        \midrule
        Parking & The parking facility has the specified parking tariff. & Parking facility & \texttt{has\_tariff} & Tariff \\
        & The tariff uses the specified billing unit, such as per hour. & Tariff & \texttt{has\_billing\_unit} & Billing unit \\
        & The tariff specifies the charge under its applicable conditions. & Tariff & \texttt{has\_charge\_amount} & Charge amount \\
        & The parking facility is near the POI. & Parking facility & \texttt{nearby\_poi} & POI \\
        & The parking facility is located in the specified administrative district. & Parking facility & \texttt{located\_in\_district} & District \\
        & The POI belongs to a specific POI type (from OSM). & POI & \texttt{is\_a\_poi\_type} & POI type \\
        \bottomrule
    \end{tabular*}
    \par\smallskip
    \begin{minipage}{0.98\textwidth}
        \footnotesize
        OSM provides POI information and native types, complemented by road and parking facility records. Road-node attributes include road name, coordinates, grade, lane number, link length, and detector position. Parking facility attributes include names, addresses and coordinates.
    \end{minipage}
\end{table*}

\subsection{Controlled Semantic Augmentation}
\label{app:kg_prompt}

Building on the factual KGs, we use GPT-6 Luna with medium reasoning effort for semantic augmentation. The augmentation output schema and label vocabularies are developed through iterative human--LLM interaction and finalized under human supervision, considering task relevance and the suitability of the semantic judgments for LLM inference. To control augmentation quality, we specify factual inputs, constrain outputs, and require abstention when evidence is insufficient. Fig.~\ref{fig:kg_prompt_template} presents an abridged augmentation prompt template.

\begin{figure}[!t]
    \centering
    \setlength{\fboxsep}{5pt}
    \fcolorbox{gray!60}{gray!4}{%
    \begin{minipage}{\dimexpr\columnwidth-2\fboxsep-2\fboxrule\relax}
    \footnotesize\ttfamily\raggedright
    \textbf{GIVEN}\par
    \detokenize{<scene / level / supplied evidence>}\par
    \detokenize{<allowed labels / output schema / label limits>}\par\smallskip

    \textbf{TASK}\par
    L1: Map each native POI type to one supported functional category, or abstain.\par
    L2 [Flow]: Given road attributes and directly associated POIs with their native types and accepted L1 functions, select up to three area-function labels.\par
    L2 [Parking]: Given facility source records and directly associated POI semantics, assess potential user group, use orientation, time-of-day orientation, and turnover tendency independently; return at most one label per dimension.\par
    L3 [Flow]: Given upstream/downstream directed paths, road attributes, the target's topological position, and accepted L2 contexts along the paths, select one network role or abstain.\par\smallskip

    \textbf{REQUIREMENTS}\par
    Preserve source facts and distinguish them from semantic inferences. Follow the supplied vocabulary and label limits. Do not determine labels from POI counts alone or use traffic states, downstream results, or fabricated relations. Abstain when evidence is insufficient.\par\smallskip

    \textbf{OUTPUT}\par
    Return mappings or labels with evidence references and concise rationales. For Flow L3, cite the paths and L2 evidence used; for Parking L2, report each dimension separately.
    \end{minipage}}
    \caption{Abridged augmentation prompt template. Placeholders supply level-specific evidence and the predefined output schema.}
    \label{fig:kg_prompt_template}
\end{figure}

The resulting semantic inferences are manually reviewed for evidence support, task relevance, and consistency with the predefined schema before incorporation into the KGs. Accepted inferences are encoded as semantic triples, linking POIs to functional categories at L1, target entities to contextual labels at L2, and road nodes to network roles at Flow L3. For reproducibility, our code repository includes the KG augmentation prompt templates, the label vocabularies, and the final augmented knowledge graphs.

\subsection{KG Statistics}
\label{app:kg_statistics}

Table~\ref{tab:kg_augmentation_statistics} summarizes the size and structural characteristics of the factual and LLM-augmented KGs in both scenarios. 

\begin{table}[!t]
    \centering
    \caption{Factual and augmented KG statistics.}
    \label{tab:kg_augmentation_statistics}
    \footnotesize
    \setlength{\tabcolsep}{3pt}
    \renewcommand{\arraystretch}{1.12}
    \begin{tabular*}{\columnwidth}{@{\extracolsep{\fill}}lrr@{}}
        \toprule
        Metric & Flow (F/A) & Parking (F/A) \\
        \midrule
        Entities & 6,739 / 6,758 & 5,078 / 5,102 \\
        Rel. & 5 / 8 & 6 / 11 \\
        Triples & \shortstack[r]{20,058 / 26,845\\(+6,602 / +142 / +43)} & \shortstack[r]{11,179 / 15,823\\(+4,382 / +262 / --)} \\
        Avg.\ deg. & 5.951 / 7.943 & 4.403 / 6.203 \\
        Density ($\times 10^{-3}$) & 0.883 / 1.175 & 0.867 / 1.216 \\
        ASPL & 3.218 / 2.728 & 4.024 / 3.590 \\
        \bottomrule
    \end{tabular*}
    \par\smallskip
    \begin{minipage}{\columnwidth}
        \footnotesize
        F/A: factual/augmented KG; parentheses: triples added at L1/L2/L3 (\textemdash: not applied). Rel.: number of relation types; Avg.\ deg.: average node degree; ASPL: average shortest path length (hops). The last three metrics are computed on the simple undirected projections of the KGs.
    \end{minipage}
\end{table}

\section{Prompts for LLM-Based Baselines}
\label{app:llm_baseline_prompts}

Fig.~\ref{fig:llm_baseline_prompt_template} presents a shared, abridged prompt template for the previously introduced LLM-based baselines: LLM-S, LLM-N, and LLM-RAG. LLM-S returns seen-node IDs, whose current observations are averaged outside the LLM. LLM-N and LLM-RAG directly return numerical estimates for unseen nodes.

\begin{figure}[!t]
\centering
\setlength{\fboxsep}{5pt}
\fcolorbox{gray!60}{gray!4}{%
\begin{minipage}{\dimexpr\columnwidth-2\fboxsep-2\fboxrule\relax}
\footnotesize\fontencoding{T1}\rmfamily\selectfont\raggedright
\textbf{GIVEN}\par
\detokenize{<scene, city, date, weekday, time, state definition/unit/range>}\par
\detokenize{<target/Seen node IDs, attributes, POI counts, Seen states at [t-2,t-1,t]>}\par
Neighborhood selection / Numerical inference: all Seen nodes.\par
LLM-RAG: top-$K$ Seen references retrieved by embedding cosine similarity (GPT: OpenAI text-embedding-3-large; Gemini: \texttt{gemini-embedding-001}).\par\smallskip
\textbf{TASK}\par
\textbf{Neighborhood selection:} Select $K$ distinct Seen nodes whose current traffic states are expected to be most similar to each target's current state, ranked by expected similarity.\par
\textbf{Numerical inference:} Estimate each target's current state using the full Seen context.\par
\textbf{LLM-RAG:} Estimate each target's current state using its assigned retrieved references and their observations. Do not replace references.\par\smallskip
\textbf{REQUIREMENTS}\par
Targets have no observed states. Use only supplied data; missing attributes are unknown. Return JSON only, with all target-node IDs and, where requested, finite estimates in the specified unit and range.\par\smallskip
\textbf{OUTPUT}\par
Neighborhood selection:\par
\detokenize{{"neighbors":{"target_id":["seen_id",...]}}}\par
Numerical inference / LLM-RAG:\par
\detokenize{{"predictions":{"target_id":value}}}
\end{minipage}}
\caption{Unified, abridged prompt template for the three LLM-based methods.}
\label{fig:llm_baseline_prompt_template}
\end{figure}

\section{LLM Embeddings with Existing Architectures}
\label{app:llm_embedding_frameworks}

This section investigates the performance of KCN, IGNNK, and MoGERNN with Qwen-Emb, Gemini-Emb, and OpenAI-Emb, using the semantic adjacency construction described in Section~\ref{sec:ablation_studies}. As shown in Table~\ref{tab:llm_semantic_adjacency}, these combinations show weaker performance than SDML (our KG-based embeddings and metric-learning architecture) in both settings. These findings highlight the limitations of directly combining existing inductive GNNs with LLM-based embeddings for urban traffic-state inference and, together with the ablation results, support the contributions of our representations and dynamic metric learning architecture.

\begin{table}[!t]
\centering
\caption{Performance of existing frameworks with LLM-based semantic adjacency matrices.}
\label{tab:llm_semantic_adjacency}
\footnotesize
\setlength{\tabcolsep}{2pt}
\renewcommand{\arraystretch}{0.98}
\setlength{\aboverulesep}{1.1pt}
\setlength{\belowrulesep}{1.1pt}
\begin{tabularx}{\linewidth}{@{}l*{3}{>{\centering\arraybackslash}X}@{}}
\toprule
\multicolumn{4}{c}{\textbf{Traffic flow (30\% missing)}} \\
\textbf{Variant} & MAE & MAPE (\%) & RMSE \\
\midrule
\rowcolor{gray!14}
\textbf{SDML (Full)} & $\boldsymbol{75.44 \pm 1.68}$ & $\boldsymbol{24.50 \pm 1.03}$ & $\boldsymbol{97.94 \pm 2.25}$ \\
\addlinespace[1pt]
\multicolumn{4}{l}{\textit{KCN}} \\
Qwen-Emb & $86.48 \pm 5.30$ & $27.98 \pm 4.26$ & $107.42 \pm 3.85$ \\
Gemini-Emb & $88.48 \pm 5.49$ & $28.48 \pm 4.17$ & $109.95 \pm 5.40$ \\
OpenAI-Emb & $87.88 \pm 5.15$ & $28.25 \pm 4.44$ & $108.55 \pm 3.67$ \\
\addlinespace[1pt]
\multicolumn{4}{l}{\textit{IGNNK}} \\
Qwen-Emb & $85.10 \pm 6.26$ & $27.95 \pm 4.91$ & $104.64 \pm 5.30$ \\
Gemini-Emb & $87.26 \pm 7.34$ & $28.21 \pm 5.25$ & $109.17 \pm 6.12$ \\
OpenAI-Emb & $84.66 \pm 7.44$ & $27.73 \pm 5.12$ & $106.39 \pm 6.77$ \\
\addlinespace[1pt]
\multicolumn{4}{l}{\textit{MoGERNN}} \\
Qwen-Emb & $87.10 \pm 2.94$ & $27.72 \pm 3.93$ & $108.25 \pm 2.61$ \\
Gemini-Emb & $87.15 \pm 2.90$ & $27.77 \pm 3.88$ & $108.31 \pm 2.54$ \\
OpenAI-Emb & $87.06 \pm 2.83$ & $27.69 \pm 3.76$ & $108.21 \pm 2.60$ \\
\bottomrule
\end{tabularx}
\par\vspace{3pt}
\begin{tabularx}{\linewidth}{@{}l*{2}{>{\centering\arraybackslash}X}@{}}
\toprule
\multicolumn{3}{c}{\textbf{Parking (20\% missing)}} \\
\textbf{Variant} & MAE & RMSE \\
\midrule
\rowcolor{gray!14}
\textbf{SDML (Full)} & $\boldsymbol{0.190 \pm 0.012}$ & $\boldsymbol{0.244 \pm 0.021}$ \\
\addlinespace[1pt]
\multicolumn{3}{l}{\textit{KCN}} \\
Qwen-Emb & $0.223 \pm 0.013$ & $0.269 \pm 0.014$ \\
Gemini-Emb & $0.226 \pm 0.013$ & $0.273 \pm 0.016$ \\
OpenAI-Emb & $0.222 \pm 0.011$ & $0.270 \pm 0.015$ \\
\addlinespace[1pt]
\multicolumn{3}{l}{\textit{IGNNK}} \\
Qwen-Emb & $0.262 \pm 0.014$ & $0.302 \pm 0.018$ \\
Gemini-Emb & $0.266 \pm 0.012$ & $0.306 \pm 0.016$ \\
OpenAI-Emb & $0.262 \pm 0.011$ & $0.300 \pm 0.015$ \\
\addlinespace[1pt]
\multicolumn{3}{l}{\textit{MoGERNN}} \\
Qwen-Emb & $0.248 \pm 0.003$ & $0.289 \pm 0.003$ \\
Gemini-Emb & $0.245 \pm 0.004$ & $0.288 \pm 0.004$ \\
OpenAI-Emb & $0.243 \pm 0.004$ & $0.285 \pm 0.004$ \\
\bottomrule
\end{tabularx}
\par\vspace{3pt}
{\scriptsize\raggedright\textit{Note:} Mean $\pm$ SD across three splits. SDML (Full) uses Our-Emb. Models: Qwen-Emb, Qwen3-Embedding-8B; Gemini-Emb, \texttt{gemini-\allowbreak{}embedding-\allowbreak{}001}; OpenAI-Emb, \texttt{text-\allowbreak{}embedding-\allowbreak{}3-\allowbreak{}large}. Rounding may obscure differences among MoGERNN variants. Best values are bold.\par}
\end{table}

\endgroup

\section*{Acknowledgments}
The work described in this paper is supported by Research Grants Council of the Hong Kong Special Administrative Region, China (Project No. PolyU/15206322 and PolyU/15227424); Otto Poon Charitable Foundation Smart Cities Research Institute, The Hong Kong Polytechnic University (CD06); Otto Poon Research Institute for Climate-Resilient Infrastructure, The Hong Kong Polytechnic University (ZH8U); and Research Centre for Digital Transformation of Tourism, The Hong Kong Polytechnic University (BBGU). The contents of this article reflect the views of the authors, who are responsible for the facts and accuracy of the information presented herein.

\bibliographystyle{IEEEtran}
\bibliography{references}

\end{document}